\documentclass[sigconf]{aamas}

\usepackage{balance} % for balancing columns on the final page
\usepackage{algorithm}
\usepackage{algpseudocode}
\usepackage{array}
\usepackage{float}
\makeatletter
\@ifundefined{submissionType}{%
  \newcommand{\doi}[1]{}%
  \newcommand{\submissionType}[1]{}%
  \newcommand{\aamasConference}{%
    \acmConference[AAMAS 2027]{Proceedings of the 26th International Conference on Autonomous Agents and Multiagent Systems (AAMAS 2027)}{3--7 May 2027}{Hanoi, Vietnam}%
  }%
}{%
  \newcommand{\aamasConference}{%
    \acmConference[AAMAS 2027]{Proceedings of the 26th International Conference on Autonomous Agents and Multiagent Systems (AAMAS 2027)}{3--7 May 2027}{Hanoi, Vietnam}{M.~Baldoni, F.~Fang, W.~Yeoh, N.~Yorke-Smith (eds.)}%
  }%
}
\makeatother

\doi{}

\makeatletter
\gdef\@copyrightpermission{
  \begin{minipage}{0.2\columnwidth}
   \href{https://creativecommons.org/licenses/by/4.0/}{\includegraphics[width=0.90\textwidth]{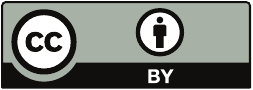}}
  \end{minipage}\hfill
  \begin{minipage}{0.8\columnwidth}
   \href{https://creativecommons.org/licenses/by/4.0/}{This work is licensed under a Creative Commons Attribution International 4.0 License.}
  \end{minipage}
  \vspace{5pt}
}
\makeatother

\setcopyright{ifaamas}
\aamasConference
\copyrightyear{2027}
\acmYear{2027}
\acmDOI{}
\acmISBN{}

\submissionType{Research Paper Track}

\title{Test-Time Morphology Adaptation\texorpdfstring{\\}{ }for Shared Model-Based Control}

\author{Bingsheng Wei}
\orcid{0000-0002-1883-0999}
\affiliation{%
  \department{College of Intelligent Robotics and Advanced Manufacturing}
  \institution{Fudan University}
  \city{Shanghai}
  \country{China}}
\email{weibingsheng@fudan.edu.cn}

\author{Ziqing Zhou}
\orcid{0000-0002-0394-4934}
\affiliation{%
  \department{College of Intelligent Robotics and Advanced Manufacturing}
  \institution{Fudan University}
  \city{Shanghai}
  \country{China}}
\email{zhouziqing@fudan.edu.cn}

\author{Yuning Chen}
\orcid{0009-0006-4969-1035}
\affiliation{%
  \department{College of Intelligent Robotics and Advanced Manufacturing}
  \institution{Fudan University}
  \city{Shanghai}
  \country{China}}
\email{chenyuning@fudan.edu.cn}

\author{Yuanjun Zhou}
\orcid{0009-0000-9542-6327}
\affiliation{%
  \department{College of Intelligent Robotics and Advanced Manufacturing}
  \institution{Fudan University}
  \city{Shanghai}
  \country{China}}
\email{yuanjunzhou25@m.fudan.edu.cn}

\author{Zhongxue Gan}
\authornote{Corresponding authors.}
\orcid{0000-0003-3873-5187}
\affiliation{%
  \department{College of Intelligent Robotics and Advanced Manufacturing}
  \institution{Fudan University}
  \city{Shanghai}
  \country{China}}
\email{ganzhongxue@fudan.edu.cn}

\author{Chun Ouyang}
\authornotemark[1]
\orcid{0000-0002-6249-4005}
\affiliation{%
  \department{College of Intelligent Robotics and Advanced Manufacturing}
  \institution{Fudan University}
  \city{Shanghai}
  \country{China}}
\email{oy\_c@fudan.edu.cn}

\newcommand{\mbody}{m_{\mathrm{body}}}
\newcommand{\mtask}{m_{\mathrm{task}}}
\newcommand{\method}{AdaMorph-MPC}
\newcommand{\ttma}{TTMA}
\newcommand{\ttmasel}{TTMA-Sel}
\newcommand{\mrand}{m^{\mathrm{rand}}}
\newcommand{\mgnn}{m^{\mathrm{gnn}}}
\newcommand{\mnear}{m^{\mathrm{def}}}
\newcommand{\mzero}{m^{0}}
\newcommand{\mavg}{m^{\mathrm{avg}}}
\newcommand{\Ltt}{\mathcal{L}_{\mathrm{TTMA}}}

\begin{abstract}
An agent that controls many robot bodies with one learned model must eventually act in a body it was not trained on. Controllers conditioned on a body description are usually deployed zero-shot, and outside the training range their performance can drop sharply even with a correct description. We study a model-based alternative that keeps all networks fixed at deployment and adapts only the body embedding. One agent with a latent world model and a planner is trained jointly on ten walker and humanoid bodies from the DeepMind Control Suite, conditioned on graph-encoder embeddings of their body descriptions. On a new body, test-time morphology adaptation (TTMA) uses 1,000 control steps of interaction: starting from the graph-encoder embedding of the new body and from the default body's embedding, it refines each by gradient descent on the world model's one-step prediction error and keeps the one whose rollout earns the higher return. On eighteen held-out bodies, TTMA raises the average return of zero-shot conditioning from 557 to 761 for walkers and from 319 to 395 for humanoids, and it improves on the default body's embedding in every seed. It outperforms model-free morphology-aware policies given the same training budget, a specialist trained on the default body, and, on humanoid bodies, reward-driven fine-tuning of that specialist with the same interaction. An analysis of the protocol shows that the two starting embeddings and the choice between them account for most of the gain, and that choosing among candidate embeddings by prediction error alone, without reward, performs comparably.
\end{abstract}


\begin{document}

\maketitle
\setcounter{footnote}{0}

\section{Introduction}
\label{sec:intro}
Suppose that a learned controller drives a walking robot and that a hardware revision makes the robot 50\% heavier than in the original design, heavier than any body the controller was trained on. The new masses are known from the design, but the controller has never acted in a body like this one. Building a new controller after every such revision means collecting data, training, and tuning all over again. Morphology-aware controllers avoid this cost by sharing one network across bodies and conditioning it on a description of each body~\cite{huang2020smp,gupta2022metamorph,xiong2023modumorph,bohlinger2024urma}.

Such a controller can meet a new body in one of three ways. The trained network can receive the description of the new body and act zero-shot~\cite{gupta2022metamorph,bohlinger2024urma}. A trained encoder can infer a latent context of the dynamics from recent transitions~\cite{kumar2021rma,rakelly2019pearl,lee2020cadm}. Or the weights can be fine-tuned with reward on the new body~\cite{hansen2024tdmpc2}. The first two options rely on a mapping learned on the training bodies, from the description or from recent transitions to the conditioning input, and this mapping can fail outside the training range, for zero-shot conditioning even when the description is exact. Given the correct description of the walker with 50\% more mass, our shared controller obtains a return of 133 out of 1,000 (Section~\ref{sec:res-ood}). Fine-tuning avoids such a mapping but updates many weights from little data.

A model-based agent has a further source of information on a new body. Its world model, conditioned on a body embedding, predicts the next state, and the error of these predictions shows, without any reward, how well a given embedding explains the body at hand. Together with the return of a few short rollouts, this error can guide the embedding. We therefore keep the network weights fixed at deployment and adapt only this embedding.

\begin{figure*}[t]
\centering
\includegraphics[width=0.96\textwidth]{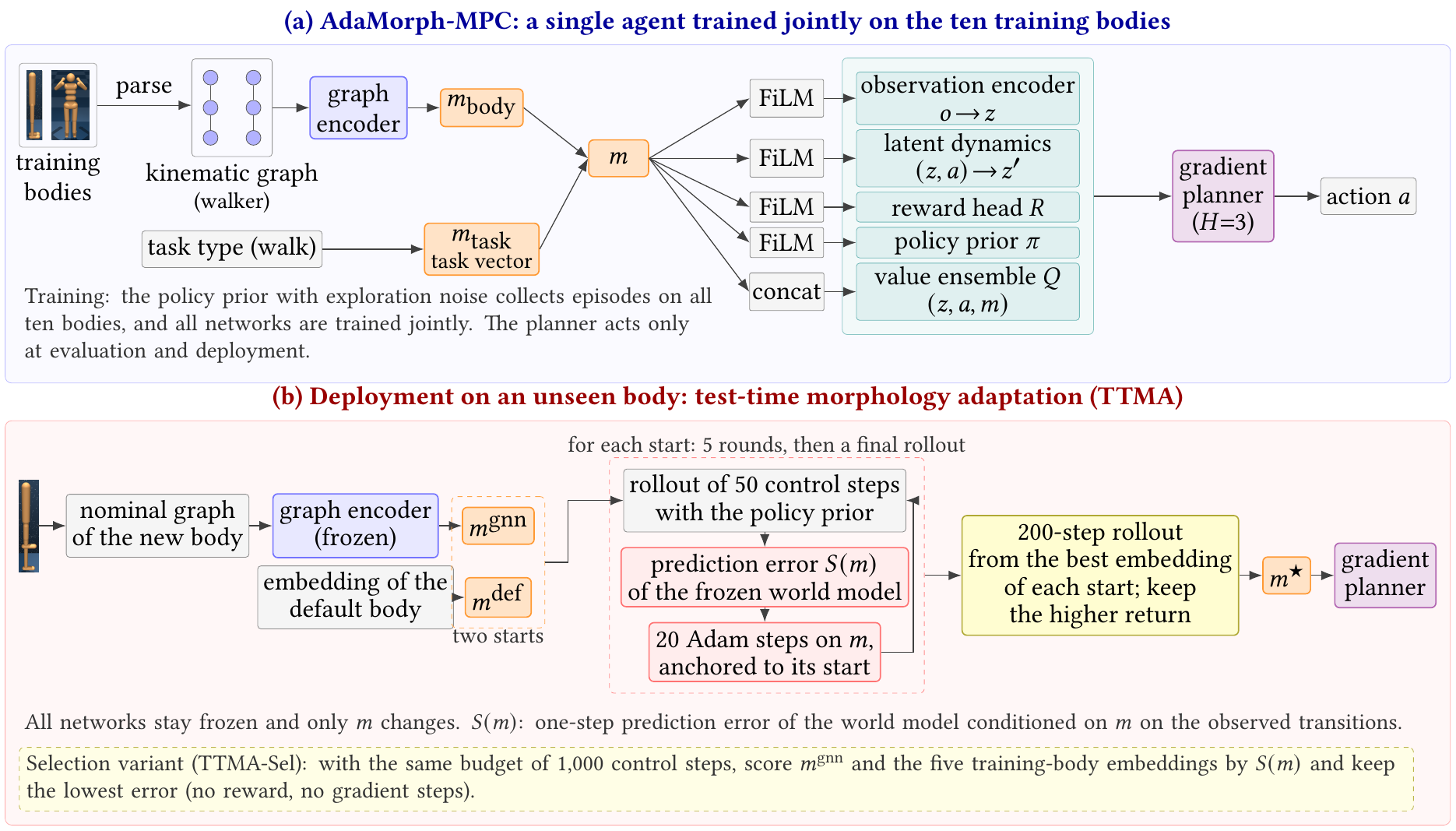}
\caption{Overview of \method{} and \ttma{}. (a) Joint training on ten bodies. A graph encoder maps each kinematic graph to the body part of $m$, conditioning the networks via FiLM or, for the value ensemble, concatenation. The noisy policy prior collects training data; the planner acts only at evaluation and deployment. (b) On an unseen body with frozen networks, \ttma{} refines the graph-encoder embedding $\mgnn$ and default-body embedding $\mnear$ by gradient steps on the world model's one-step prediction error $S(m)$ over policy-prior rollouts, compares the highest-return embedding from each start in 200-step rollouts, and plans with the better one. \ttmasel{} instead selects the candidate of lowest $S(m)$.}
\label{fig:overview}
\Description{Two-panel block diagram. Top panel, a single agent trained jointly on the ten training bodies: pictures of a walker and a humanoid are parsed into a kinematic graph, drawn for the walker as two separate chains of three joint nodes. A graph encoder turns the graph into the body part of the embedding, and the task type walk gives a task vector. Their concatenation m feeds FiLM blocks of the observation encoder, the latent dynamics, the reward head and the policy prior, and a concatenation block of the value ensemble. These networks feed a gradient planner with horizon 3, which outputs the action. A note says that during training the policy prior with exploration noise collects episodes on all ten bodies and all networks are trained jointly, and that the planner acts only at evaluation and deployment. Bottom panel, deployment on an unseen body: the frozen graph encoder applied to the nominal graph of the new body gives m-gnn, and the embedding of the default body gives m-def; these are the two starts. For each start, a loop of five rounds runs a rollout of 50 control steps with the policy prior, computes the prediction error S(m) of the frozen world model on the transitions, and takes 20 Adam steps on m anchored to its start; a final rollout follows. A 200-step rollout from the best embedding of each start decides which one is kept, and the kept embedding m-star is passed to the gradient planner. A note says that all networks stay frozen and only m changes, and that S(m) is the one-step prediction error of the world model conditioned on m. A dashed box describes the selection variant TTMA-Sel, which, with the same budget of 1,000 control steps, scores m-gnn and the five training-body embeddings by S(m) and keeps the lowest error, without reward or gradient steps.}
\end{figure*}

We build this idea on DC-MPC~\cite{scannell2025dcmpc}, a model predictive control (MPC) agent that, at every step, plans a short action sequence with a world model in a discrete latent space and executes the first action. In our agent, \method{}, a graph encoder maps the description of each body to a body embedding, and this embedding conditions every learned component, so that one agent can be trained on many bodies at once (Figure~\ref{fig:overview}). Because the planner evaluates actions with the conditioned reward head, value ensemble, and policy prior, changing the embedding alters both the predicted dynamics and the actions that the planner chooses. A discriminative term trains the world model to predict each body's transitions better with its own embedding than with others.

At deployment, \emph{test-time morphology adaptation} (\ttma{}) collects 1,000 control steps on the new body with all networks frozen. It starts from two embeddings (the graph-encoder embedding of the new body and the embedding of the family's default body), refines each by gradient descent on the prediction error, as context-adaptation methods do~\cite{zintgraf2019cavia,kirchmeyer2022coda}, and keeps the refined embedding whose rollout earns the higher return. A selection variant, \ttmasel{}, uses prediction error alone, scoring the graph-encoder and family training embeddings on the same transitions and keeping the lowest-error one.

We train one agent on five walker and five humanoid bodies from the DeepMind Control Suite and deploy it on eighteen held-out bodies whose masses or leg lengths lie outside the training range. On the walker with 50\% more mass, \ttma{} raises the return from 133 to 887. Averaged over the held-out bodies, it improves on zero-shot conditioning, on the fixed embedding of the default body, and on the specialist of the default body in both families. With the same 1,000 control steps, reward-driven fine-tuning of that specialist matches \ttma{} on walkers but stays 170 points below it on humanoids. \ttmasel{} reaches comparable returns without reward, also on twelve further bodies that combine two changes.

Our contributions are as follows:
\begin{enumerate}
\item We condition every learned component of a DC-MPC agent, and hence its planning objective, on a body embedding computed by a graph encoder, and train one agent jointly on bodies of two families, with a discriminative term so that the world model's prediction error depends on the embedding.
\item We propose \ttma{}, which adapts this agent to a new body without changing its weights: it refines the body embedding from two starts with the world model's prediction error and keeps the better result by return. A selection variant, \ttmasel{}, selects an embedding by prediction error alone.
\item On held-out bodies, we compare \ttma{} with zero-shot conditioning, a default-body specialist, model-free morphology-aware policies, and weight fine-tuning with the same interaction, and analyze where its gain comes from.
\end{enumerate}

\section{Related Work}
\label{sec:related}
\paragraph{Morphology-aware control.}
NerveNet passes messages along the kinematic graph of a robot~\cite{wang2018nervenet}, and Shared Modular Policies (SMP) apply one shared module at every actuator~\cite{huang2020smp,pathak2019assembling}. Transformer policies attend over limb tokens instead~\cite{kurin2021amorpheus,gupta2022metamorph,trabucco2022anymorph}. ModuMorph generates the parameters of a transformer policy with morphology-conditioned hypernetworks~\cite{xiong2023modumorph}, and URMA (Unified Robot Morphology Architecture) maps joint descriptions to actions through a universal morphology encoder and decoder~\cite{bohlinger2024urma}. GET-Zero distills embodiment-specific experts into a graph embodiment transformer that transfers zero-shot to unseen hand configurations~\cite{patel2025getzero}. All of these methods learn a policy without a dynamics model and use the body description, if they receive one, unchanged at deployment. Hardware-conditioned policies come closest to our setting, as their implicit variant estimates a hardware code on a new robot while it fine-tunes the policy~\cite{chen2018hcp}. We instead condition a world model on a learned body embedding and adapt this embedding at deployment, with the description and all weights fixed.

\paragraph{Model-based control.}
Model-based agents derive behavior from learned dynamics, either by training a policy on imagined rollouts~\cite{ha2018worldmodels,janner2019mbpo,hafner2020dreamer,hafner2021dreamerv2,hafner2025dreamerv3} or by planning~\cite{chua2018pets,williams2017mppi,hafner2019planet,schrittwieser2020muzero,hansen2022tdmpc}. DC-MPC plans over discrete latent codes with learned value estimates~\cite{scannell2025dcmpc}. TD-MPC2 trains one world model on many tasks and embodiments, conditioned on a learned task embedding. For a held-out task it fine-tunes the whole model with online reinforcement learning and initializes the new task embedding from a similar training task~\cite{hansen2024tdmpc2}. Graph networks have also served as learned forward models of physical systems~\cite{sanchez2018graphphysics}; we use one only to encode the body description. Function-encoder neural ODEs identify a new system in closed form from a short window of online transitions, without gradient updates, and then plan with the identified model~\cite{ingebrand2024zeroshot}. \ttma{} shares the idea of keeping the learned model fixed and identifying a low-dimensional quantity on the new system. In our case the quantity is a body embedding that also conditions the value function and the policy used by the planner.

\paragraph{Adaptation and identification.}
Many methods infer the dynamics parameters, or a latent context that summarizes them, from recent experience with a trained encoder. Examples are rapid motor adaptation~\cite{kumar2021rma}, UP-OSI~\cite{yu2017uposi}, proprioceptive locomotion controllers~\cite{lee2020quadruped}, PEARL~\cite{rakelly2019pearl}, and context-aware dynamics models~\cite{lee2020cadm}. Model-based meta-reinforcement learning adapts a dynamics model to recent transitions~\cite{nagabandi2019learningadapt}, and domain randomization and meta-learning prepare a policy for new dynamics during training~\cite{tobin2017dr,peng2018simtoreal,finn2017maml}. PAR adapts policies to morphology changes with plentiful source-domain data and about $10^5$ rewarded transitions in the target domain~\cite{lyu2024par}. Other methods update a small conditioning vector by gradient descent while the network stays fixed. CAVIA meta-trains a network so that a few gradient steps on a small set of context parameters adapt it to a new task~\cite{zintgraf2019cavia}, and CoDA fits the low-dimensional context of a hypernetwork-conditioned dynamics model to a new physical system~\cite{kirchmeyer2022coda}. \ttma{} applies this approach to our body embedding. Choosing among a finite set of models by their prediction error goes back to adaptive control with multiple models~\cite{narendra1997multiplemodels}, and T-MCL selects among specialized dynamics heads by their error on recent transitions~\cite{seo2020tmcl}. \ttmasel{} carries this principle over to the embeddings of one shared, morphology-conditioned world model, and it needs neither a separately trained context encoder nor reward on the new body.

\section{Method}
\label{sec:method}
We consider an agent that controls robot bodies from a family whose members share a kinematic structure but differ in physical parameters such as link masses and segment lengths. Each body $b$ defines a Markov decision process $(\mathcal{S}_b,\mathcal{A}_b,P_b,r,\gamma)$ whose states are the standard proprioceptive observations of the body (link orientations or joint angles, torso or head height, and velocities), whose actions are joint torques, and whose reward $r$ encodes the same task, walking, for every body. Within a family only the transition function $P_b$ depends on the body. We write $o$ for the observation, which here equals the state. The agent receives the nominal \emph{body description} $d_b$ of each body, taken from the design: the kinematic tree of the body, in which each actuated joint is annotated with its type, its axis, the mass and rotational inertia of the link it moves, the offset length of that link from its parent, and its depth in the tree. It is trained with reward on a set of training bodies. At deployment it faces a new body $b^\star$ of the same family, receives $d_{b^\star}$, and may interact with $b^\star$ for 1,000 control steps before its return over an episode of 1,000 simulator steps is measured. Each action is repeated for two simulator steps. Figure~\ref{fig:overview} gives an overview of our agent, and Table~\ref{tab:modules} lists its learned components.\footnote{Supplementary material follows the references (Sections~S1--S4).}

\subsection{Backbone: Planning with a Discrete Latent World Model}
\label{sec:backbone}
We take the world model and the value and policy losses from DC-MPC~\cite{scannell2025dcmpc}, which learns five components from replay data. An \emph{observation encoder} maps an observation $o$ to a discrete latent code $z$ of 512 symbols, each taking one of 15 values, by rounding a continuous vector onto a small fixed grid. A \emph{latent dynamics} model predicts, for each of the 512 positions, a distribution over the 15 values of the next code given $z$ and an action $a$. A \emph{reward head} predicts the reward, an ensemble of five \emph{value networks} estimates the return of $(z,a)$, and a \emph{policy prior} proposes an action from $z$.

DC-MPC selects actions with MPPI, a sampling-based planner. We replace it with a cheaper gradient-based trajectory optimizer, in the spirit of DiffTORI~\cite{wan2024difftori}. At each control step of an evaluation episode, the agent encodes the current observation into $z_0$ and initializes all $H=3$ actions of a sequence $a_{0:H-1}$ with the action that the policy prior proposes at $z_0$. The horizon can be this short because the value ensemble estimates the return beyond it, as in TD-MPC~\cite{hansen2022tdmpc}. The agent then takes three steps of gradient ascent (Adam, learning rate 0.05) on the planning objective
\begin{equation}
\label{eq:plan}
J=\sum_{h=0}^{H-1}\gamma^h R_\xi(z_h,a_h,m)+\gamma^H\bar Q_\psi\big(z_H,\pi_\eta(z_H,m),m\big),
\end{equation}
where $R_\xi$ is the reward head, $\pi_\eta$ the policy prior, and $\bar Q_\psi$ the mean of the value ensemble. The actions are clipped to $[-1,1]$ after each gradient step. Note that one model step corresponds to one simulator step, whereas a control step lasts two. The code $z_{h+1}$ is the expected next code, whose entries average the 15 grid values weighted by their predicted probabilities, so $J$ is differentiable in the actions. The body embedding $m$ enters Eq.~\eqref{eq:plan} because every component is conditioned on it (Section~\ref{sec:embedding}). The agent executes the first action and plans again at the next step. During training it collects data with the policy prior plus exploration noise, without planning.

\subsection{Conditioning on a Body Embedding}
\label{sec:embedding}
To share one agent across bodies, we condition every component on an embedding $m=[\mbody,\mtask]\in\mathbb{R}^{96}$. Walker and humanoid bodies have different numbers of sensors and actuators, so observations are zero-padded to 78 entries, and the policy prior always outputs 21 action entries, of which a walker executes the first six.

\paragraph{Body part.}
A graph encoder computes $\mbody\in\mathbb{R}^{88}$ from the body description $d_b$. Each node of the graph is an actuated joint, described by twelve numbers that encode the attributes listed above. Each edge connects a joint to the first actuated joint of the nearest ancestor link that has one. The torso is not actuated, so the graph is a forest, which for the walker consists of two leg chains. A change of mass alters the mass and inertia entries of every node, whereas a change of segment length alters only the offset lengths of the knee and ankle joints. The encoder embeds each node with a two-layer perceptron and applies two message-passing steps~\cite{gilmer2017mpnn,battaglia2018graphnets}, in which a node is updated from its own state, the state of its parent, and the mean state of its children. The node states are then averaged, which also joins the trees of the forest, and projected linearly to $\mbody$. Each training body's embedding is recomputed from its graph at every update rather than stored as a free parameter.

\paragraph{Task part.}
The task part $\mtask\in\mathbb{R}^{8}$ is read from a learned lookup table over four task types and is trained by the same loss as the graph encoder. Since all bodies in this study perform the walk task, only the walk entry of the table is trained. This entry is shared by all bodies and acts as a learned offset of the conditioning input.

\paragraph{FiLM conditioning.}
The embedding conditions the observation encoder, the dynamics model, the reward head, and the policy prior through feature-wise linear modulation (FiLM)~\cite{perez2018film}. For each of these four components, a small hypernetwork~\cite{ha2017hypernetworks} maps $m$ to a scale vector $\alpha(m)$ and a shift vector $\beta(m)$ for one layer, namely the output of the observation encoder before rounding and the last hidden layer of the dynamics model, reward head, and policy prior. The activation $u$ of that layer becomes $(1+\alpha(m))\odot u+\beta(m)$, where $\odot$ is the elementwise product. Each hypernetwork is a two-layer perceptron with 128 hidden units whose output layer is initialized at zero, so training starts from an unmodulated network. A hypernetwork has no loss of its own and is trained end to end by the loss of the component it modulates. The value ensemble receives $m$ as an extra input next to $z$ and $a$, which leaves the batched five-network ensemble of the backbone unchanged. It plays no part in \ttma{}'s prediction error, though the planner evaluates it at the adapted embedding.

\begin{table}[t]
\caption{Learned components of \method{}, their training losses, and their status on an unseen body (WM: world-model loss with Eq.~\eqref{eq:disc}; TD: temporal-difference loss; PL: policy loss).}
\label{tab:modules}
\centering
\small
\setlength{\tabcolsep}{2.5pt}
\begin{tabular}{llll}
\toprule
Component & Maps & Trained by & Unseen body \\
\midrule
graph encoder & graph $\rightarrow\mbody$ & WM & frozen \\
task lookup table & task type $\rightarrow\mtask$ & WM & frozen \\
FiLM hypernetworks & $m\rightarrow$ scale, shift & WM, PL & frozen \\
observation encoder & $(o,m)\rightarrow z$ & WM & frozen \\
dynamics, reward head & $(z,a,m)\rightarrow z',r$ & WM & frozen \\
value ensemble & $(z,a,m)\rightarrow$ return & TD & frozen \\
policy prior & $(z,m)\rightarrow a$ & PL & frozen \\
embedding $m$ & -- & -- & adapted \\
\bottomrule
\end{tabular}
\end{table}

\subsection{Joint Training with a Discriminative Term}
\label{sec:training}
Joint training proceeds in rounds. In each round, the agent collects one episode on each training body and stores it in the replay buffer of that body. Once the smoothed training return of a body exceeds 600 and has stopped improving, the body is visited only every tenth round. Each update draws a batch of 384 short sequences from all buffers, with a double share for each humanoid body. The losses follow DC-MPC. In the \emph{world-model loss}, the dynamics model predicts the discrete codes of the next five observations, with a cross-entropy loss against the codes that the observation encoder assigns to them, and the reward head predicts the observed rewards with a squared-error loss. The \emph{value loss} trains the value ensemble by temporal-difference learning with target networks, and the \emph{policy loss} trains the policy prior and its hypernetwork to maximize the value estimate. Because the value and policy losses treat $m$ as fixed, their gradients reach neither the graph encoder nor the task table.

\paragraph{Discriminative term.}
A dynamics model trained on several bodies can lower the world-model loss while largely ignoring $m$, because the current observation already says much about the body, for example through its heights and velocities. For the embedding to be adapted from prediction error, however, the error has to depend on $m$. We therefore compare, for each sampled transition, how well the model predicts it with the correct embedding and with other embeddings. Take a transition $(o_t,a_t,o_{t+1})$ of body $b$ with embedding $m_b$ and let $z_t=\mathrm{enc}(o_t,m_b)$. Let $\ell(m')$ be the cross-entropy between the dynamics prediction $p_\theta(\cdot\mid z_t,a_t,m')$ and the codes of $o_{t+1}$ encoded with $m_b$, averaged over the 512 positions. The discriminative term
\begin{equation}
\label{eq:disc}
\mathcal{L}_{\mathrm{disc}}=-\log\frac{\exp\bigl(-\ell(m_b)\bigr)}{\sum_{m'\in\mathcal{M}}\exp\bigl(-\ell(m')\bigr)}
\end{equation}
is a softmax classification loss in the style of InfoNCE~\cite{oord2018cpc}. The set $\mathcal{M}$ contains the embeddings of the ten training bodies and two random embeddings drawn anew for each batch. Each random embedding is drawn per dimension from a Gaussian whose mean is the mean of the training embeddings and whose standard deviation is twice the larger of 0.1 and their standard deviation in that dimension (0.2 for the task part, which all training bodies share). Intuitively, the model has to recognize which body produced a transition from how well each embedding predicts it. The random embeddings are meant to raise the error of embeddings away from the training bodies, so that the error stays informative there. The term is applied to the first transition of each sampled sequence and added to the world-model loss with weight 0.5. Its weight grows linearly from zero over the first 200 rounds, as early graph-encoder embeddings are nearly identical across bodies.

\subsection{Test-Time Morphology Adaptation}
\label{sec:ttma}
On an unseen body, all network weights stay frozen and \ttma{} adapts the embedding from a short interaction.

\paragraph{Prediction error.}
A rollout of $T$ control steps yields $2T$ transitions $(o_t,a_t,o_{t+1})$ at the simulator rate, because each action is held for two simulator steps. For a set $\mathcal{D}$ of such transitions, the prediction error of an embedding $m$ is
\begin{equation}
\label{eq:score}
S(m;\mathcal{D})=\frac{1}{|\mathcal{D}|}\sum_{(o_t,a_t,o_{t+1})\in\mathcal{D}}\Big\|\tilde z_{t+1}(m)-\mathrm{enc}(o_{t+1},m)\Big\|^2_{\mathrm{avg}},
\end{equation}
where $\tilde z_{t+1}(m)$ is the expected next code that the dynamics model predicts from $a_t$ and $z_t=\mathrm{enc}(o_t,m)$, and $\|\cdot\|^2_{\mathrm{avg}}$ is the mean of the squared entries. Note that $m$ enters both the prediction and the target code, because the observation encoder is also conditioned on $m$. This mirrors the world-model loss, in which the encoder and the dynamics model are both conditioned on the embedding of the training body; since the correct embedding of a new body is unknown, each candidate is scored in its own latent space. Intuitively, $S(m;\mathcal{D})$ measures how well the frozen model, conditioned on $m$, explains the transitions that the new body actually produced. Squared error on expected codes is a smooth counterpart of the training cross-entropy.

\paragraph{Refinement from two starts.}
\ttma{} starts from two embeddings: $\mgnn$, which the graph encoder computes from the description of the new body, and the embedding $\mnear$ of the family's default body, both with the walk entry of the task table. The two complement each other, since $\mgnn$ carries the description of the new body, whereas $\mnear$ is an embedding at which the networks were trained. From each start $m_0$ it runs five rounds. Each round collects a rollout of 50 control steps, records its return, and applies 20 Adam steps to $m$ on the loss
\begin{equation}
\label{eq:ttma}
\begin{aligned}
\Ltt(m)={}&S(m;\mathcal{D}_g)+\lambda_{\mathrm{body}}\|\mbody-m_{0,\mathrm{body}}\|^2_{\mathrm{avg}}\\
&+\lambda_{\mathrm{task}}\|\mtask-m_{0,\mathrm{task}}\|^2_{\mathrm{avg}},
\end{aligned}
\end{equation}
where $\mathcal{D}_g$ holds the transitions of round $g$ and the anchor terms keep $m$ near its start ($\lambda_{\mathrm{body}}=1$ and $\lambda_{\mathrm{task}}=0.1$, with learning rates 0.01 for $\mbody$ and 0.05 for $\mtask$). The target code in $S$ is re-encoded with the current $m$ at every step, without gradient. In these rollouts the agent acts with the policy prior rather than the planner and adds Gaussian noise with standard deviation~1 before the output nonlinearity of the policy, which is the exploration setting at the start of training. The embedding that produced the highest-return rollout is stored while the optimization continues from the latest one, and a final rollout scores the last update. The stored embeddings of the two starts are then compared on a rollout of 200 control steps each, again with the policy prior, and the agent plans with the one of higher return (Algorithm~\ref{alg:ttma}). In total, \ttma{} uses 1,000 control steps, 200 gradient steps on $m$, and the measured return, changing no network weights.

\begin{algorithm}[t]
\caption{Test-time morphology adaptation (\ttma{})}
\label{alg:ttma}
\begin{algorithmic}[1]
\Require frozen agent; nominal description $d$ of the new body; $G=5$ rounds, $K=20$ steps, $T=50$, $T_{\mathrm{sel}}=200$
\For{$m_0\in\{\mgnn,\mnear\}$} \Comment{$\mgnn$ from $d$}
  \State $m\gets m_0$;\quad $R^\star\gets-\infty$
  \For{$g=1,\dots,G$}
    \State $\tau\gets$ roll out the policy prior under $m$ for $T$ control steps
    \If{$R(\tau)>R^\star$} $R^\star\gets R(\tau)$;\ $m^\star_{m_0}\gets m$
    \EndIf
    \For{$k=1,\dots,K$}
      \State $m\gets\operatorname{AdamStep}\big(m,\nabla_m\Ltt(m)\big)$ \Comment{Eq.~\eqref{eq:ttma}}
    \EndFor
  \EndFor
  \State $\tau\gets$ roll out under $m$ for $T$ control steps
  \If{$R(\tau)>R^\star$} $m^\star_{m_0}\gets m$
  \EndIf
  \State $R_{\mathrm{sel}}(m_0)\gets$ return of a $T_{\mathrm{sel}}$-step rollout under $m^\star_{m_0}$
\EndFor
\State \Return $m^\star_{m_0}$ with the higher $R_{\mathrm{sel}}(m_0)$
\end{algorithmic}
\end{algorithm}

\paragraph{Selection variant (\ttmasel{}).}
The same error can also choose an embedding without reward. \ttmasel{} collects the 1,000 control steps in ten rollouts of 50 steps under $\mgnn$ and ten under $\mnear$, with the same policy noise, scores six candidates, $\mgnn$ and the embeddings of the family's five training bodies, by Eq.~\eqref{eq:score} on all 2,000 transitions, and plans with the candidate of lowest error. It takes no gradient step and uses no reward, and five of its six candidates are embeddings at which the networks were trained.

\section{Experiments}
\label{sec:experiments}
\begin{figure*}[t]
\centering
\includegraphics[width=0.96\textwidth]{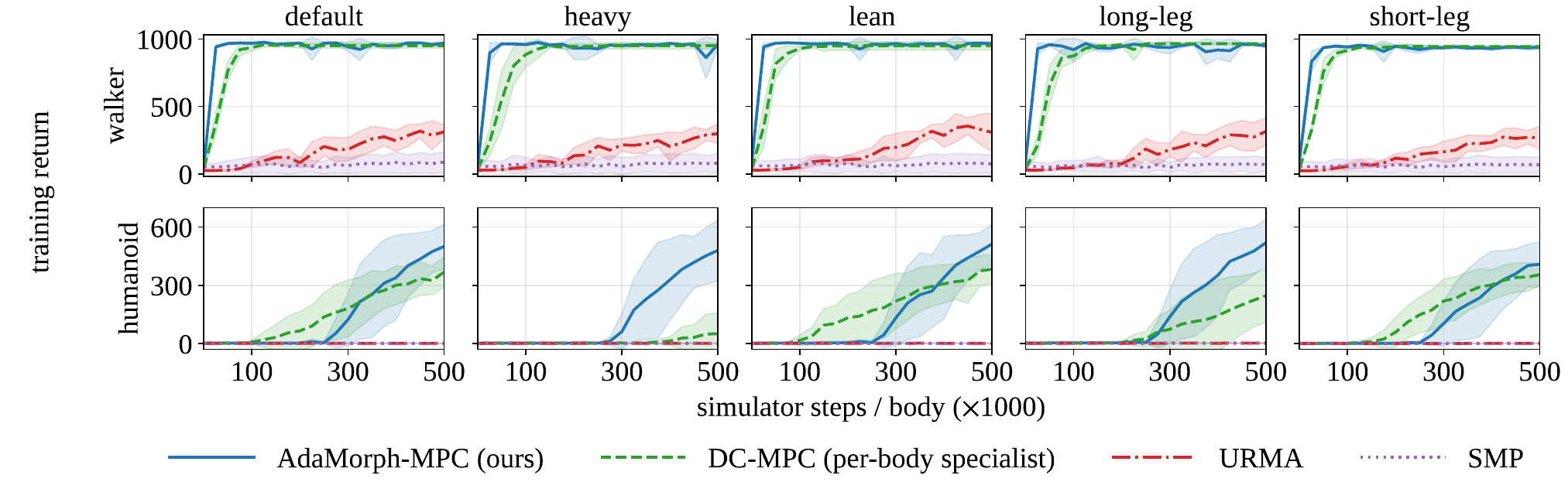}
\caption{Training curves on the ten training bodies (top: walker; bottom: humanoid; mean $\pm$ SD over five seeds). \method{} and DC-MPC show smoothed training-episode returns (early-stopped specialists held at their last value); URMA and SMP show periodic evaluations. For joint methods, steps per body equal total steps divided by ten.}
\label{fig:curves}
\Description{Ten panels in two rows, one per training body (columns: default, heavy, lean, long-leg, short-leg; rows: walker, humanoid). Each panel plots training return against simulator steps per body from 0 to 500 thousand for AdaMorph-MPC, the DC-MPC per-body specialists, URMA, and SMP, with shaded standard-deviation bands. On the walker bodies AdaMorph-MPC reaches about 950 within the first 50 thousand steps and DC-MPC somewhat later, while URMA stays below about 350 and SMP below about 100. On the humanoid bodies AdaMorph-MPC starts rising after about 250 thousand steps and ends between about 400 and 520, DC-MPC rises earlier and more slowly and ends lower on every body, and URMA and SMP stay near zero.}
\end{figure*}

\subsection{Setup}
\label{sec:setup}
\paragraph{Bodies and task.}
We use the walker and humanoid bodies of the DeepMind Control Suite~\cite{tassa2020dmcontrol}, simulated with MuJoCo~\cite{todorov2012mujoco}. Each family has five training bodies, namely the default body, two mass variants (heavy and lean) that scale the total mass by 1.2 and 0.8 without changing the geometry, and two leg variants (long-leg and short-leg) that scale both leg segments by 1.2 and 0.8. Each family also has nine held-out bodies outside the training range: heavy and lean (mass $\times1.5$ and $\times0.6$), shin$\pm$ and thigh$\pm$ ($\times1.4$ or $\times0.6$ on one segment of both legs), leg$\pm$ (both segments), and leg asym (one leg $\times1.4$, the other $\times0.6$). The heavy walker is the robot of Section~\ref{sec:intro}.

\paragraph{Training.}
\method{}, URMA, and SMP are each trained jointly on the ten training bodies with about 5M simulator steps, or 500K per body on average; as in their original papers, URMA is trained with PPO and SMP with TD3. Each DC-MPC specialist trains for up to 500 episodes of 1,000 simulator steps until its return plateaus. All methods share five random seeds.

\paragraph{Baselines.}
The \emph{DC-MPC specialist}~\cite{scannell2025dcmpc} is our backbone with the gradient planner but without morphology conditioning, trained on a single body. On a held-out body we deploy the specialist of the family's default body. \emph{URMA}~\cite{bohlinger2024urma} and \emph{SMP}~\cite{huang2020smp} are model-free morphology-aware policies trained jointly on the ten training bodies. Both receive per-joint descriptions in the URMA format, which include link mass, inertia, and segment length. Without deployment interaction, our frozen network can also act with the default-body embedding $\mnear$ or with the \emph{zero-shot} embedding, which pairs the graph-encoder output for the new body with the average of the four task-table entries; with the walk entry instead, the held-out family averages are almost unchanged (553 and 324 instead of 557 and 319 in Table~\ref{tab:ood}). Section~\ref{sec:res-protocol} adds methods that use the same 1,000 control steps as \ttma{}. \emph{DC-MPC\,+\,fine-tuning} runs the policy prior of the default-body specialist on the new body in twenty rollouts of 50 control steps with exploration noise of standard deviation 0.1, the end value of its training schedule. After each rollout, it makes one world-model and value update per collected control step with its training losses, and a policy update every second update. This is the reward-driven fine-tuning that TD-MPC2 applies to held-out tasks~\cite{hansen2024tdmpc2}, shortened to our budget. \emph{\method{}\,+\,fine-tuning} applies the same procedure to our shared network with the embedding fixed to $\mnear$, and \emph{\ttma{}\,+\,network} also updates the observation encoder and dynamics model with the loss of Eq.~\eqref{eq:ttma} at their training learning rate. \emph{\ttma{} without refinement} skips gradient steps and chooses between $\mgnn$ and $\mnear$ by return alone.

\paragraph{Evaluation.}
The return is the undiscounted sum of the native rewards over one episode of 1,000 simulator steps, so it is at most 1,000. For each body and seed we average five deterministic evaluation episodes, in which the model-based methods plan with Eq.~\eqref{eq:plan}, and URMA and SMP act with their policies. Deployment rollouts do not count toward the reported return. Unless stated otherwise, tables give the mean and standard deviation over the five seeds, and a family average first averages the bodies within each seed. For key comparisons between two methods, we give the mean per-seed difference with a 95\% $t$-interval, and we call a difference \emph{consistent} when it has the same sign in all five seeds.

\subsection{Training Bodies}
\label{sec:res-indist}
Figure~\ref{fig:curves} shows learning on the ten training bodies. The shared controller reaches its final walker level within about 50K simulator steps per body, earlier than the specialists. After training, evaluation with the planner gives family averages of $957\pm17$ for the shared controller and $957\pm10$ for the specialists on the walker bodies, and $542\pm134$ and $304\pm159$ on the humanoid bodies (standard deviation over the 25 body and seed returns). URMA and SMP reach $302\pm81$ and $76\pm60$ on the walker bodies and do not learn to walk on the humanoid bodies ($1.3\pm0.8$ and $1.2\pm0.9$). One shared controller thus matches walker specialists and exceeds separately trained humanoid specialists on average.

\subsection{Held-Out Bodies}
\label{sec:res-ood}
\begin{table*}[t]
\caption{Return on the eighteen held-out bodies (mean $\pm$ SD over five seeds; family averages computed per seed first; bold marks highest mean per row and family). Zero-shot, $\mnear$, and \ttma{} share one frozen network; only \ttma{} uses 1,000 deployment control steps.}
\label{tab:ood}
\centering
\small
\setlength{\tabcolsep}{4pt}
\begin{tabular}{lcccc@{\hspace{12pt}}cccc}
\toprule
 & \multicolumn{4}{c}{Walker family} & \multicolumn{4}{c}{Humanoid family} \\
\cmidrule(lr){2-5}\cmidrule(lr){6-9}
Body & DC-MPC & zero-shot & $\mnear$ & \ttma{} & DC-MPC & zero-shot & $\mnear$ & \ttma{} \\
\midrule
heavy & $790\pm117$ & $133\pm175$ & $883\pm47$ & $\mathbf{887\pm119}$ & $197\pm72$ & $144\pm159$ & $230\pm145$ & $\mathbf{281\pm137}$ \\
lean & $877\pm39$ & $450\pm472$ & $949\pm14$ & $\mathbf{965\pm15}$ & $279\pm69$ & $367\pm216$ & $446\pm85$ & $\mathbf{475\pm70}$ \\
shin$+$ & $863\pm65$ & $963\pm15$ & $895\pm47$ & $\mathbf{967\pm20}$ & $300\pm72$ & $\mathbf{522\pm166}$ & $493\pm173$ & $520\pm164$ \\
shin$-$ & $809\pm49$ & $944\pm8$ & $881\pm20$ & $\mathbf{945\pm14}$ & $242\pm94$ & $397\pm116$ & $358\pm107$ & $\mathbf{437\pm142}$ \\
thigh$+$ & $790\pm90$ & $944\pm19$ & $933\pm48$ & $\mathbf{969\pm18}$ & $259\pm98$ & $429\pm102$ & $462\pm81$ & $\mathbf{522\pm111}$ \\
thigh$-$ & $523\pm78$ & $\mathbf{923\pm39}$ & $632\pm107$ & $907\pm81$ & $213\pm67$ & $281\pm173$ & $361\pm104$ & $\mathbf{422\pm140}$ \\
leg$+$ & $315\pm186$ & $151\pm156$ & $340\pm139$ & $\mathbf{559\pm202}$ & $270\pm67$ & $466\pm152$ & $412\pm151$ & $\mathbf{500\pm173}$ \\
leg$-$ & $339\pm38$ & $421\pm49$ & $326\pm35$ & $\mathbf{485\pm64}$ & $154\pm46$ & $138\pm114$ & $197\pm64$ & $\mathbf{240\pm65}$ \\
leg asym & $101\pm62$ & $81\pm60$ & $131\pm67$ & $\mathbf{162\pm66}$ & $\mathbf{178\pm94}$ & $129\pm70$ & $141\pm73$ & $156\pm77$ \\
\addlinespace
\textbf{average} & $601\pm41$ & $557\pm74$ & $664\pm18$ & $\mathbf{761\pm30}$ & $232\pm59$ & $319\pm61$ & $344\pm97$ & $\mathbf{395\pm109}$ \\
\bottomrule
\end{tabular}
\end{table*}

Table~\ref{tab:ood} evaluates the frozen network on the eighteen held-out bodies with the zero-shot embedding, with the fixed default-body embedding, and after \ttma{}. \ttma{} raises the family averages from 557 to 761 for walkers and from 319 to 395 for humanoids, consistently in both families. It also improves consistently on the fixed $\mnear$, which needs no interaction and reaches 664 and 344. The gains are 97 points for walkers (95\% interval $[57,137]$) and 50 points for humanoids ($[28,73]$), and \ttma{} has the higher mean on all eighteen bodies. The default-body DC-MPC specialist reaches 601 and 232, and \ttma{} exceeds it in all five seeds for walkers and in four of the five seeds for humanoids. URMA and SMP, which already reach low returns on the training bodies within the same budget, remain low on the held-out bodies, with family averages of 191 and 68 for walkers and at most 2 for humanoids.

Per body, \ttma{} has the highest mean on fifteen of the eighteen bodies. Zero-shot conditioning is competitive on the walker shin$\pm$ and thigh$\pm$ bodies but poor on the heavy, lean, leg$+$, and leg asym walkers. We believe that outside the training range the graph encoder can produce embeddings unlike any that the networks were trained with, even though the description itself is correct. On these four walkers $\mnear$ is a better start; \ttma{} lifts heavy-walker return from 133 to 887 and leg$+$ from 151 to 559.

\subsection{Analysis of the Deployment Protocol}
\label{sec:res-protocol}
\begin{table}[t]
\caption{Deployment methods with 1,000 control steps per held-out body (family averages, mean $\pm$ SD over five seeds). Updates: parameters modified (net: encoder and dynamics). \ttma{} without refinement selects between $\mgnn$ and $\mnear$ by return; \ttmasel{} selects by prediction error.}
\label{tab:deploy}
\centering
\small
\setlength{\tabcolsep}{2.5pt}
\begin{tabular}{lllcc}
\toprule
Method & Updates & Reward & Walker & Humanoid \\
\midrule
DC-MPC\,+\,fine-tuning & weights & yes & $771\pm31$ & $225\pm54$ \\
\method{}\,+\,fine-tuning & weights & yes & $691\pm56$ & $286\pm79$ \\
\ttma{}\,+\,network & $m$, net & yes & $782\pm36$ & $368\pm99$ \\
\ttma{} & $m$ & yes & $761\pm30$ & $395\pm109$ \\
\ttma{} without refinement & -- & yes & $764\pm30$ & $397\pm112$ \\
\ttmasel{}, 2 candidates & -- & no & $763\pm15$ & $381\pm110$ \\
\ttmasel{}, 6 candidates & -- & no & $799\pm18$ & $386\pm96$ \\
\bottomrule
\end{tabular}
\end{table}

Table~\ref{tab:deploy} compares \ttma{} with other methods that use the same 1,000 control steps on each held-out body: weight fine-tuning, \ttma{}\,+\,network, \ttma{} without refinement, and \ttmasel{} with two and with six candidates.

\paragraph{Weight updates.}
Reward-driven fine-tuning raises the walker average of the DC-MPC specialist from 601 to 771, on par with \ttma{} (\ttma{} minus fine-tuning: $-10$, $[-61,41]$). Its humanoid average does not improve (225 versus 232) and ends 170 points below \ttma{} ($[19,320]$; consistent). On the leg$+$ and leg asym walkers, fine-tuning ends above \ttma{} (902 versus 559 and 273 versus 162), possibly because weight updates, unlike \ttma{}, can move the model beyond the training bodies. Fine-tuning our shared network, which starts from the same weights as \ttma{}, stays consistently below \ttma{} in both families and lowers the humanoid average below that of the fixed $\mnear$ (286 versus 344). Updating the observation encoder and dynamics model together with the embedding (\ttma{}\,+\,network) raises the walker average of \ttma{} by 21 points and lowers its humanoid average by 26 points, both consistently. Likely, 1,000 control steps are too few to reliably update humanoid model weights.

\paragraph{Refinement and choice.}
\begin{table}[t]
\caption{\ttma{} refined from single starts versus both starts ($\mgnn$ and $\mnear$) with return-based selection (held-out family averages, mean $\pm$ SD over five seeds; walk task entry).}
\label{tab:init}
\centering
\small
\setlength{\tabcolsep}{4pt}
\begin{tabular}{lcc}
\toprule
Start & Walker & Humanoid \\
\midrule
zero body part ($\mzero$) & $118\pm104$ & $309\pm83$ \\
average body part ($\mavg$) & $588\pm114$ & $109\pm150$ \\
graph encoder ($\mgnn$) & $593\pm121$ & $329\pm71$ \\
default body ($\mnear$) & $651\pm9$ & $342\pm97$ \\
$\mgnn$ and $\mnear$ (\ttma{}) & $761\pm30$ & $395\pm109$ \\
\bottomrule
\end{tabular}
\end{table}

In Table~\ref{tab:init}, \ttma{} refines a single start instead of two. From the graph-encoder embedding alone, it reaches 593 for walkers and 329 for humanoids, and from the default-body embedding alone 651 and 342. A zero body part and the average body part of the ten training bodies are worse starts (118 and 588 for walkers, and 309 and 109 for humanoids, respectively). With both starts and the choice between them, \ttma{} reaches 761 and 395, and the choice keeps the embedding refined from $\mgnn$ in 24 of the 45 walker cases and 26 of the 45 humanoid cases (nine bodies and five seeds). \ttma{} without refinement, which chooses between the two starts by the returns of the selection rollouts alone, reaches almost the same family averages, 764 and 397; the 95\% intervals of \ttma{} minus this variant are $[-38,31]$ and $[-15,11]$. Most of \ttma{}'s gain thus comes from choosing between two complementary starts.

\paragraph{Selection by prediction error.}
The prediction error can also make the choice. Between the same two starts, \ttmasel{} gives almost the same walker average as \ttma{} without refinement and a 16-point lower humanoid average. Adding the family's other four training embeddings as candidates raises its walker average consistently, by 35 points, mostly on the leg$+$ and leg$-$ walkers (220 and 104 points), for which the long-leg and short-leg embeddings become available, while the humanoid average changes little. Compared with \ttma{}, \ttmasel{} is 38 points higher for walkers and 9 points lower for humanoids, and it uses no reward. As Table~\ref{tab:picks} shows, it usually picks the training body that is physically closest to the new body. Across all five seeds it picks lean for both lean bodies, short-leg for walker shin$-$ and both leg$-$ bodies, and long-leg for walker thigh$+$ and humanoid leg$+$.

\begin{table}[t]
\caption{Candidate chosen by \ttmasel{} per held-out body (seeds out of five), from $\mgnn$ and the five family training embeddings.}
\label{tab:picks}
\centering
\small
\setlength{\tabcolsep}{3pt}
\begin{tabular}{lll}
\toprule
Held-out body & Walker & Humanoid \\
\midrule
heavy & default 3, heavy 1, lean 1 & heavy 3, lean 1, default 1 \\
lean & lean 5 & lean 5 \\
shin$+$ & $\mgnn$ 4, long-leg 1 & lean 2, long-leg 2, default 1 \\
shin$-$ & short-leg 5 & short-leg 4, lean 1 \\
thigh$+$ & long-leg 5 & lean 2, long-leg 2, $\mgnn$ 1 \\
thigh$-$ & $\mgnn$ 3, short-leg 2 & short-leg 4, lean 1 \\
leg$+$ & long-leg 3, lean 1, default 1 & long-leg 5 \\
leg$-$ & short-leg 5 & short-leg 5 \\
leg asym & lean 3, short-leg 2 & lean 4, short-leg 1 \\
\bottomrule
\end{tabular}
\end{table}

\begin{table}[t]
\caption{Return on the twelve combined-change bodies (six per family; family averages, mean $\pm$ SD over five seeds). Fixed $\mgnn$ uses the walk task entry, unlike zero-shot in Table~\ref{tab:ood}.}
\label{tab:fresh}
\centering
\small
\setlength{\tabcolsep}{3pt}
\begin{tabular}{llcc}
\toprule
Method & Interaction & Walker & Humanoid \\
\midrule
DC-MPC specialist & none & $694\pm32$ & $242\pm48$ \\
fixed $\mgnn$ & none & $521\pm152$ & $279\pm64$ \\
fixed $\mnear$ & none & $686\pm22$ & $347\pm88$ \\
\ttma{} & 1,000 control steps & $711\pm87$ & $350\pm87$ \\
\ttma{} without refinement & 1,000 control steps & $689\pm65$ & $355\pm88$ \\
\ttmasel{} & 1,000 control steps & $762\pm36$ & $341\pm88$ \\
\bottomrule
\end{tabular}
\end{table}

\paragraph{Combined changes.}
We further evaluate \ttma{} and \ttmasel{} on twelve held-out bodies that change two factors at once, the combined-change bodies (Table~\ref{tab:fresh}). Per family, four of them scale the mass by 1.3 or 0.7 together with both leg segments by 1.3 or 0.7, and two scale the thigh by 1.3 and the shin by 0.7 or the reverse. \ttma{} improves consistently on the fixed graph-encoder embedding in both families, by 190 and 71 points, and stays close to the fixed $\mnear$. \ttmasel{} improves consistently on the fixed $\mnear$ for walkers, by 76 points ($[17,136]$), mostly on the two walkers with shortened legs. On humanoids, fixed $\mnear$, \ttma{}, and \ttmasel{} score 341--350, roughly 100 points above the DC-MPC specialist.

\paragraph{Discriminative term.}
\begin{figure}[t]
\centering
\includegraphics[width=0.67\columnwidth]{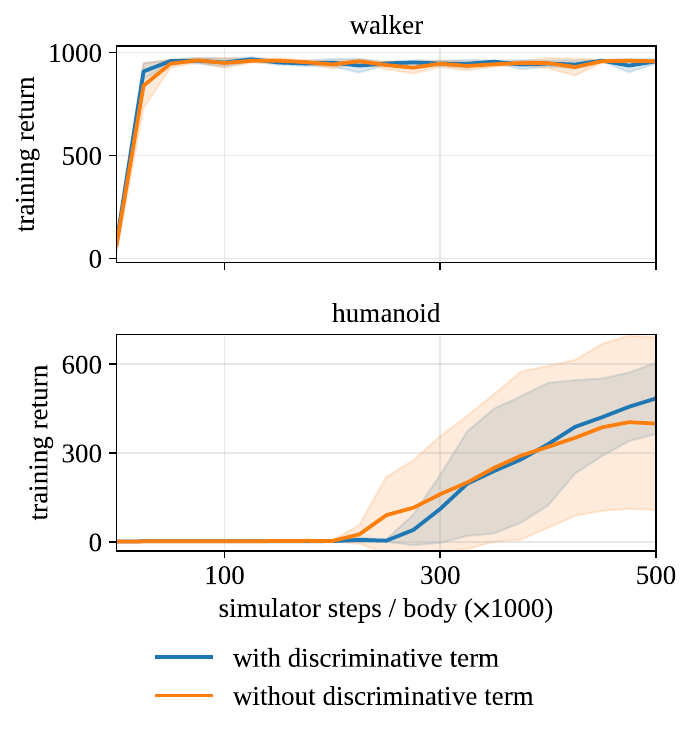}
\caption{Training curves with (blue) and without (orange) the discriminative term (top: walker; bottom: humanoid; smoothed training-episode return, family mean $\pm$ SD over five seeds; steps per body as in \mbox{Figure~\ref{fig:curves}}).}
\label{fig:mdisc}
\Description{Two stacked panels, walker on top and humanoid below, plotting training return against simulator steps per body from 0 to 500 thousand for models trained with (blue) and without (orange) the discriminative term, with shaded standard-deviation bands. On the walker panel both curves rise to about 950 within the first 50 thousand steps and stay there. On the humanoid panel both curves stay near zero for the first 200 thousand steps; the curve without the term then starts rising, the curve with the term from about 250 thousand steps, and at 500 thousand steps the curve with the term is higher and its band narrower.}
\end{figure}
\begin{table}[t]
\caption{Held-out family averages with and without the discriminative term (mean $\pm$ SD over five seeds; one frozen model per row).}
\label{tab:mdisc}
\centering
\small
\setlength{\tabcolsep}{3pt}
\begin{tabular}{llcccc}
\toprule
Term & Family & zero-shot & $\mnear$ & \ttma{} & \ttmasel{} \\
\midrule
with & walker & $557\pm74$ & $664\pm18$ & $761\pm30$ & $799\pm18$ \\
 & humanoid & $319\pm61$ & $344\pm97$ & $395\pm109$ & $386\pm96$ \\
without & walker & $597\pm114$ & $622\pm42$ & $692\pm37$ & $764\pm46$ \\
 & humanoid & $269\pm206$ & $225\pm161$ & $268\pm201$ & $292\pm215$ \\
\bottomrule
\end{tabular}
\end{table}

We also trained a model without the discriminative term. In Figure~\ref{fig:mdisc}, the final walker training returns are the same with and without the term, whereas with the term the final humanoid training return is higher and varies less across seeds ($484\pm120$ versus $399\pm291$). Table~\ref{tab:mdisc} repeats the held-out evaluation with both models. Without the term, the fixed $\mnear$ is lower in both families, most on humanoid bodies, where it falls below zero-shot conditioning (225 versus 269). \ttma{} still improves consistently on the fixed $\mnear$ in both families, but on humanoid bodies it no longer improves on zero-shot conditioning (268 versus 269), while it still gains 95 points for walkers. \ttmasel{} still improves on zero-shot conditioning in both families, by 167 and 23 points. This suggests that the term mainly makes the embeddings of the training bodies, such as the default-body start of \ttma{} and five of the six candidates of \ttmasel{}, more useful on new bodies.

\section{Conclusion}
We presented \method{}, a model-based agent whose learned components are conditioned on a body embedding computed from the description of each body, and \ttma{}, which adapts the frozen agent to a new body by refining this embedding with the world model's prediction error on a short stretch of interaction. A single controller matched per-body specialists on the walker training bodies and exceeded them on the humanoid bodies. On held-out bodies, \ttma{} improved on zero-shot conditioning, on the default body's embedding, and on the default body's specialist, and with the same interaction it matched reward-driven fine-tuning of that specialist on walkers and clearly exceeded it on humanoids. The analysis showed that the choice of the starting embedding matters most and that the prediction error alone can make this choice without reward. All our bodies keep the kinematic tree of their family and perform the walk task; training on bodies with added or removed joints, on further tasks, and on new families would show whether the adaptation carries over to such changes. \ttma{} also collects its 1,000 control steps with the noisy policy prior, and on a real robot these exploratory rollouts could cause falls, so they would need a safety mechanism such as a fallback controller or bounded actions. Finally, since most of the gain came from the choice of embedding, richer sets of starting and candidate embeddings may help on bodies farther from the training range.

\clearpage
\bibliographystyle{ACM-Reference-Format}
\bibliography{refs}
\balance

\clearpage
\onecolumn
\providecommand{\nobalance}{}\nobalance
\setcounter{section}{0}
\setcounter{table}{0}
\setcounter{figure}{0}
\setcounter{algorithm}{0}
\renewcommand{\thesection}{S\arabic{section}}
\renewcommand{\thetable}{S\arabic{table}}
\renewcommand{\thefigure}{S\arabic{figure}}
\renewcommand{\thealgorithm}{S\arabic{algorithm}}
\def\theHsection{S\arabic{section}}
\def\theHtable{S\arabic{table}}
\def\theHfigure{S\arabic{figure}}
\def\theHalgorithm{S\arabic{algorithm}}

\begin{center}
{\LARGE\bfseries Supplementary Material\\[4pt]
\large Test-Time Morphology Adaptation for Shared Model-Based Control\\[8pt]}
\end{center}

\noindent This supplement gives the body definitions, the implementation details, per-body results for the comparisons of the main paper, and further measurements of the deployment protocols. Section, table, figure, algorithm, and equation numbers without the prefix ``S'' refer to the main paper. Unless stated otherwise, all numbers are computed from the same per-seed evaluation files as the main paper, with five seeds and sample standard deviations.

\section{Bodies}
\label{sec:s-bodies}
\begin{figure}[H]
\centering
\includegraphics[width=\textwidth]{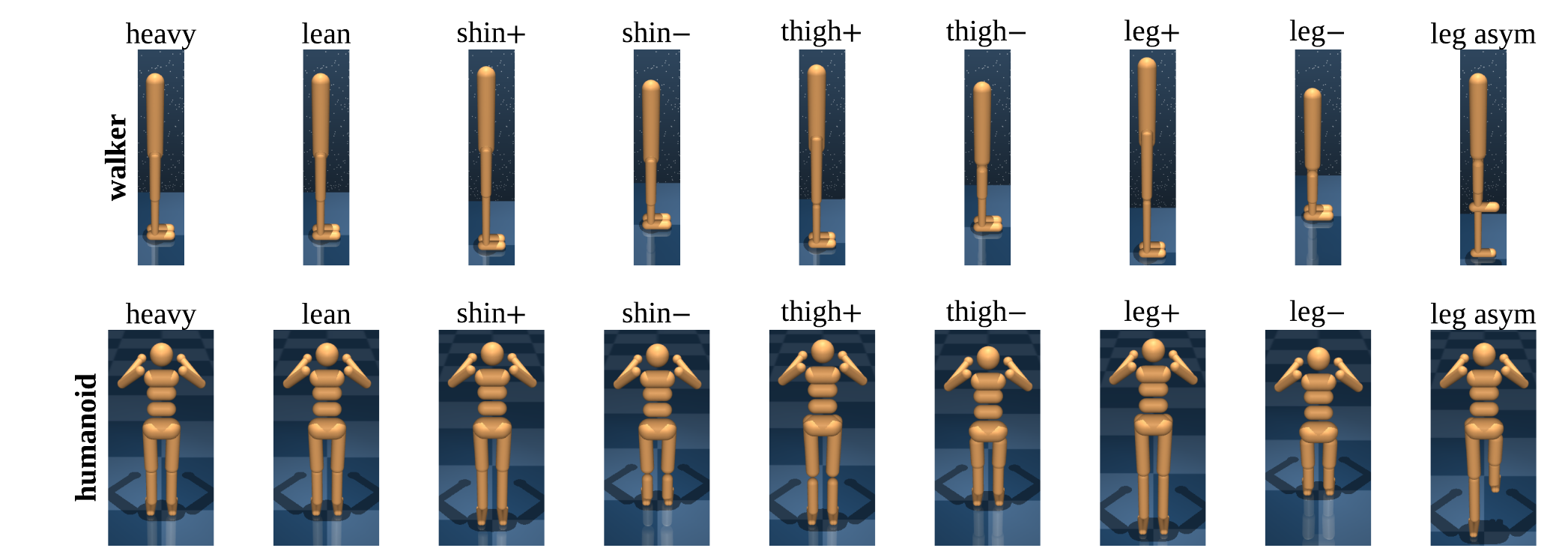}
\caption{The eighteen held-out bodies (top: walker; bottom: humanoid), drawn standing on the floor at a common scale within each family. Heavy and lean change only mass and inertia, not the geometry, and look identical to the default body. The leg$\pm$ bodies exceed the training leg variants ($\times1.2$, $\times0.8$) by a further factor of about 1.17 and 0.75.}
\label{fig:s-oodgallery}
\Description{Gallery of the eighteen held-out walker and humanoid bodies standing on the floor at a common scale within each family.}
\end{figure}

\begin{figure}[H]
\centering
\includegraphics[width=0.7\textwidth]{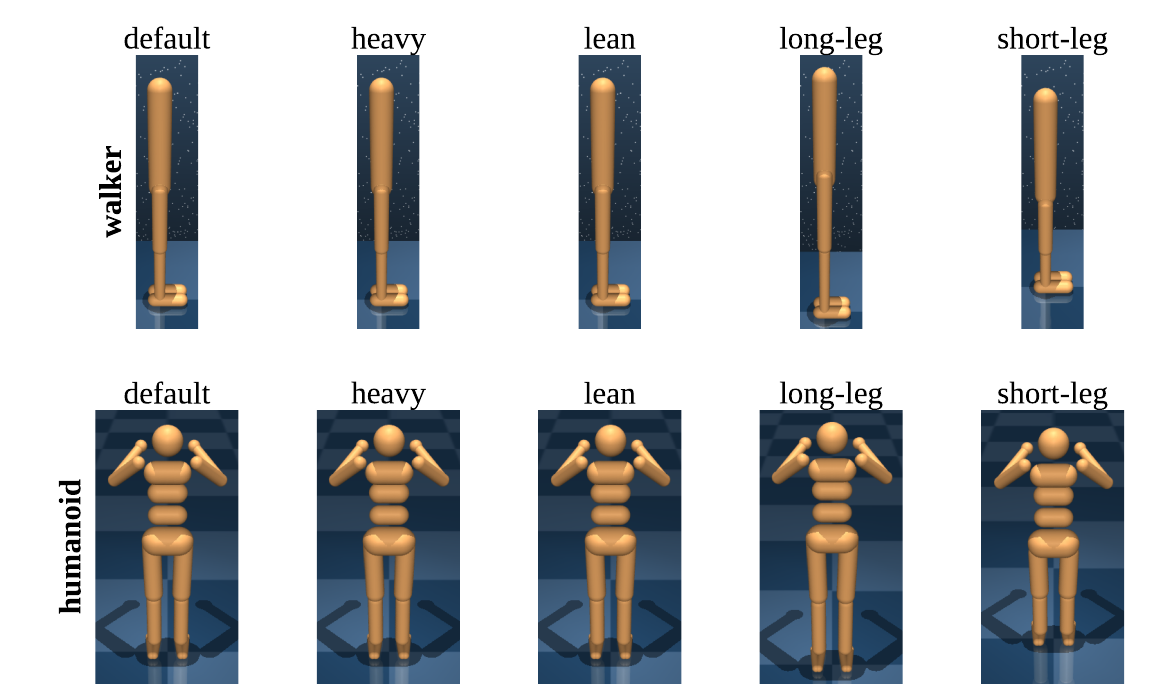}
\caption{The ten training bodies (top: walker; bottom: humanoid), drawn standing on the floor at a common scale within each family.}
\label{fig:s-traingallery}
\Description{Gallery of the ten training walker and humanoid bodies standing on the floor at a common scale within each family.}
\end{figure}

Table~\ref{tab:s-trainbodies} defines the ten training bodies, Table~\ref{tab:s-oodbodies} the eighteen held-out bodies, and Table~\ref{tab:s-freshbodies} the twelve combined-change bodies. Figure~\ref{fig:s-oodgallery} shows the held-out bodies and Figure~\ref{fig:s-traingallery} the training bodies. Every definition is applied to both families. Mass variants scale the mass and rotational inertia of every link and leave the geometry unchanged. Segment variants scale the length of the named leg segments of both legs, leave the feet unchanged, move the child links to the new segment ends, and keep the mass and inertia of every link. The hinges keep their positions within their links; the last two columns of Tables~\ref{tab:s-trainbodies}--\ref{tab:s-freshbodies} give the resulting hip--knee and knee--ankle distances in the initial pose. In the body description, a mass change alters the mass and inertia entries of every node, and a segment change alters only the offset lengths of the knee and ankle joints. The asymmetric variant scales the two legs in opposite directions. No variant changes the number of joints or the kinematic tree.

\begin{table}[H]
\centering\small
\caption{Training bodies (relative to the default body). The definition gives the factor applied to the length of each leg segment; the last two columns give the measured hip--knee and knee--ankle distances relative to the default body of the family.}
\label{tab:s-trainbodies}
\begin{tabular}{llll}
\toprule
Name & Definition & Walker & Humanoid \\
\midrule
default & unmodified DeepMind Control Suite body & 1.00, 1.00 & 1.00, 1.00 \\
heavy & mass $\times1.2$ (geometry unchanged) & 1.00, 1.00 & 1.00, 1.00 \\
lean & mass $\times0.8$ (geometry unchanged) & 1.00, 1.00 & 1.00, 1.00 \\
long-leg & both leg segments $\times1.2$ & 1.31, 1.10 & 1.18, 1.16 \\
short-leg & both leg segments $\times0.8$ & 0.69, 0.90 & 0.82, 0.84 \\
\bottomrule
\end{tabular}
\end{table}

\begin{table}[H]
\centering\small
\caption{Held-out bodies (relative to the default body). The definition gives the factor applied to the length of each leg segment; the last two columns give the measured hip--knee and knee--ankle distances relative to the default body of the family (long leg / short leg for leg asym).}
\label{tab:s-oodbodies}
\begin{tabular}{llll}
\toprule
Name & Definition & Walker & Humanoid \\
\midrule
heavy & mass $\times1.5$ (geometry unchanged) & 1.00, 1.00 & 1.00, 1.00 \\
lean & mass $\times0.6$ (geometry unchanged) & 1.00, 1.00 & 1.00, 1.00 \\
shin$+$ & shin $\times1.4$ & 1.22, 1.20 & 1.00, 1.32 \\
shin$-$ & shin $\times0.6$ & 0.78, 0.80 & 1.00, 0.68 \\
thigh$+$ & thigh $\times1.4$ & 1.40, 1.00 & 1.35, 1.00 \\
thigh$-$ & thigh $\times0.6$ & 0.60, 1.00 & 0.65, 1.00 \\
leg$+$ & both leg segments $\times1.4$ & 1.62, 1.20 & 1.35, 1.32 \\
leg$-$ & both leg segments $\times0.6$ & 0.38, 0.80 & 0.65, 0.68 \\
leg asym & one leg $\times1.4$, the other $\times0.6$ & 1.62, 1.20 / 0.38, 0.80 & 1.35, 1.32 / 0.65, 0.68 \\
\bottomrule
\end{tabular}
\end{table}

\begin{table}[H]
\centering\small
\caption{Combined-change bodies (relative to the default body), each combining two changes. The definition gives the factor applied to the length of each leg segment; the last two columns give the measured hip--knee and knee--ankle distances relative to the default body of the family.}
\label{tab:s-freshbodies}
\begin{tabular}{llll}
\toprule
Name & Definition & Walker & Humanoid \\
\midrule
heavy, long legs & mass $\times1.3$, both leg segments $\times1.3$ & 1.47, 1.15 & 1.27, 1.24 \\
lean, short legs & mass $\times0.7$, both leg segments $\times0.7$ & 0.53, 0.85 & 0.73, 0.76 \\
heavy, short legs & mass $\times1.3$, both leg segments $\times0.7$ & 0.53, 0.85 & 0.73, 0.76 \\
lean, long legs & mass $\times0.7$, both leg segments $\times1.3$ & 1.47, 1.15 & 1.27, 1.24 \\
long thigh, short shin & thigh $\times1.3$, shin $\times0.7$ & 1.13, 0.85 & 1.27, 0.76 \\
short thigh, long shin & thigh $\times0.7$, shin $\times1.3$ & 0.87, 1.15 & 0.73, 1.24 \\
\bottomrule
\end{tabular}
\end{table}

\section{Implementation Details}
\label{sec:s-impl}
Tables~\ref{tab:s-hparams}--\ref{tab:s-deploy-hparams} list the settings of \method{} and of the deployment protocols.

\begin{table}[H]
\centering\small
\caption{Settings of \method{}.}
\label{tab:s-hparams}
\begin{tabular}{p{0.34\textwidth}p{0.58\textwidth}}
\toprule
Setting & Value \\
\midrule
\multicolumn{2}{l}{\emph{Joint training}}\\
training bodies, task & 5 walker + 5 humanoid, walk \\
action repeat; episode length & 2; 1,000 simulator steps \\
schedule & 5 random-action episodes per body, then 800 rounds; each round collects one episode per body that is not throttled \\
plateau rule & a body whose training return (exponential moving average, factor 0.9) exceeds 600 and has not reached a new best for 35 episodes, after at least 60 episodes, is visited only every tenth round \\
total interaction & about 5.1M simulator steps, including the random-action episodes \\
batch & 384 sequences of 5 transitions; equal share per body, humanoid bodies weighted $\times2$ \\
updates & one update per collected control step \\
optimizers & AdamW, learning rate $10^{-4}$, weight decay 0.01 (world model, graph encoder, $\mtask$); Adam, $3\cdot10^{-4}$ (value, policy) \\
other & discount 0.99; target-network rate 0.005; gradient clipping 20; policy updated every second value update; target-policy noise 0.2 (clipped at 0.3); value target uses the minimum of 2 randomly chosen value networks out of 5 \\
exploration & Gaussian noise on the pre-$\tanh$ policy output, standard deviation decreasing linearly from 1.0 to 0.1 over the first 50 collected episodes \\
\addlinespace
\multicolumn{2}{l}{\emph{World model}}\\
observation / action padding & 78 / 21 entries \\
latent state & 512 discrete symbols with 15 values each (grid levels $5\times3$) \\
networks & encoder: one hidden layer of 256 units; dynamics, reward, policy: three hidden layers of 512 units; value: two hidden layers of 512 units; all hidden layers with LayerNorm and Mish \\
world-model loss & cross-entropy on the codes of the next 5 observations + reward squared error, both weighted $0.9^h$ at prediction step $h$ \\
FiLM hypernetworks & $96\to128$ (Mish) $\to2\times$width, output layer initialized to zero; applied to the encoder output (before rounding), the last hidden layer of the dynamics, reward, and policy networks \\
value input & $[z,a,m]$ concatenated \\
\bottomrule
\end{tabular}
\end{table}

\begin{table}[H]
\centering\small
\caption{Settings of \method{} (continued).}
\label{tab:s-hparams2}
\begin{tabular}{p{0.34\textwidth}p{0.58\textwidth}}
\toprule
Setting & Value \\
\midrule
\multicolumn{2}{l}{\emph{Morphology embedding}}\\
graph & nodes = actuated joints (walker 6, humanoid 21); 12 features: joint type (3), joint axis (3), link mass and diagonal inertia (4), offset length to the parent link (1), depth (1) \\
graph encoder & node perceptron (two layers, 64 units); two message-passing rounds with residual updates from own, parent, and mean-of-children states; mean pooling; linear map to 88 \\
$\mtask$ & 8 entries; lookup table over 4 task types, initialized from $\mathcal{N}(0,0.1^2)$; only the walk entry receives gradients, and weight decay shrinks the other three toward zero; the zero-shot embedding uses the average of the four entries \\
\addlinespace
\multicolumn{2}{l}{\emph{Discriminative term}}\\
weight & 0.5, increased linearly from 0 over the first 200 rounds \\
candidates & 10 training embeddings + 2 random embeddings per batch, drawn per dimension from $\mathcal{N}(\mu_d,(2\sigma_d)^2)$ with $\mu_d,\sigma_d$ the mean and standard deviation of the training embeddings ($\sigma_d\ge0.1$) \\
where & first transition of each sequence; target codes encoded with the correct embedding \\
\addlinespace
\multicolumn{2}{l}{\emph{Planner}}\\
planning & horizon 3; 3 Adam steps with learning rate 0.05 on the action sequence; initialized by the policy prior; expected next codes; terminal value = mean of the value ensemble \\
walker actions & the policy prior outputs 21 entries, of which a walker executes the first 6; when \method{} or DC-MPC plans on a held-out walker body, the 15 unexecuted entries are set to zero \\
\bottomrule
\end{tabular}
\end{table}

\begin{table}[H]
\centering\small
\caption{Settings of the deployment protocols (1,000 control steps on each new body).}
\label{tab:s-deploy-hparams}
\begin{tabular}{p{0.34\textwidth}p{0.58\textwidth}}
\toprule
Setting & Value \\
\midrule
\multicolumn{2}{l}{\emph{\ttma{} (refinement from two starts)}}\\
schedule & 2 starts ($\mgnn$, $\mnear$, both with the walk entry as task part); $G=5$ rounds; $K=20$ Adam steps per round; $T=50$ control steps per rollout; selection rollouts of $T_{\mathrm{sel}}=200$ control steps \\
optimization & Adam on Eq.~(4) of the main paper; learning rates 0.01 ($\mbody$) and 0.05 ($\mtask$); anchor weights 1.0 and 0.1; target codes re-encoded with the current $m$ at every step, without gradient \\
budget & 1,000 control steps (2,000 simulator steps), 200 gradient steps on $m$; the measured return stores the best embedding of each start and selects between the starts \\
\addlinespace
\multicolumn{2}{l}{\emph{\ttmasel{} (selection)}}\\
candidates & $\mgnn$ and the embeddings of the family's five training bodies (six in total), all with the walk entry as task part \\
data & 10 rollouts of 50 control steps under $\mgnn$ and 10 under $\mnear$: 1,000 control steps, 2,000 simulator-step transitions \\
choice & lowest prediction error, Eq.~(3) of the main paper, on all collected transitions; no reward, no gradient step \\
\addlinespace
\multicolumn{2}{l}{\emph{Rollouts (both)}}\\
policy & policy prior with Gaussian noise of standard deviation 1.0 on the pre-$\tanh$ output \\
\addlinespace
\multicolumn{2}{l}{\emph{Methods with network updates (same budget)}}\\
fine-tuning & 20 rollouts of 50 control steps with exploration noise 0.1; replay buffer with new-body data only; one world-model and value update per collected control step (1,000 updates) and a policy update every second step, with the training losses and fresh optimizer states; \method{}\,+\,fine-tuning keeps $m=\mnear$ and omits the discriminative term \\
\ttma{}\,+\,network & \ttma{} schedule; Adam also updates the observation encoder and dynamics networks (including their hypernetworks) with learning rate $10^{-4}$ and gradient clipping 20; each start adapts its own copy of the network, stored together with its embedding \\
\bottomrule
\end{tabular}
\end{table}

\paragraph{Evaluation.}
Each method is evaluated with deterministic episodes of 1,000 simulator steps. Model-based methods use the planner; URMA and SMP use their policies. For each body and seed, five deterministic evaluation episodes are averaged. All deployment rollouts are excluded from the reported returns.

\section{Per-Body Results}
\label{sec:s-perbody}
The tables below give per-body results for the comparisons of Section~4 of the main paper. Table~\ref{tab:s-fixed} also includes a random embedding $\mrand$, and Table~\ref{tab:s-init} gives \ttma{} refined from single starts. Table~\ref{tab:s-paired} lists the paired per-seed differences for the main comparisons.
\begin{table}[h]
\caption{Per-body return on the training bodies (mean $\pm$ standard deviation over five seeds). \method{} and DC-MPC plan; URMA and SMP use their policies.}
\label{tab:s-indist}
\centering
\small
\setlength{\tabcolsep}{3pt}
\begin{tabular}{lcccc}
\toprule
Body & \method{} & DC-MPC & URMA & SMP \\
\midrule
\multicolumn{5}{l}{\emph{Walker family}} \\
\quad default & $964\pm6$ & $954\pm14$ & $303\pm82$ & $88\pm77$ \\
\quad heavy & $964\pm13$ & $958\pm7$ & $259\pm71$ & $79\pm70$ \\
\quad lean & $958\pm22$ & $961\pm9$ & $332\pm81$ & $74\pm66$ \\
\quad long-leg & $948\pm26$ & $963\pm8$ & $317\pm108$ & $71\pm53$ \\
\quad short-leg & $953\pm5$ & $949\pm9$ & $299\pm73$ & $67\pm58$ \\
\multicolumn{5}{l}{\emph{Humanoid family}} \\
\quad default & $566\pm138$ & $388\pm75$ & $1.1\pm0.2$ & $1.2\pm0.5$ \\
\quad heavy & $528\pm143$ & $56\pm118$ & $1.4\pm0.2$ & $1.2\pm0.8$ \\
\quad lean & $572\pm141$ & $402\pm68$ & $1.8\pm1.3$ & $1.3\pm0.3$ \\
\quad long-leg & $558\pm139$ & $287\pm123$ & $1.6\pm0.6$ & $2.0\pm1.5$ \\
\quad short-leg & $486\pm148$ & $387\pm71$ & $0.5\pm0.3$ & $0.4\pm0.2$ \\
\bottomrule
\end{tabular}
\end{table}

\begin{table}[h]
\caption{URMA and SMP on the held-out bodies (mean $\pm$ standard deviation over five seeds).}
\label{tab:s-mf}
\centering
\small
\setlength{\tabcolsep}{3pt}
\begin{tabular}{lcc}
\toprule
Body & URMA & SMP \\
\midrule
\multicolumn{3}{l}{\emph{Walker family}} \\
\quad heavy & $241\pm44$ & $80\pm63$ \\
\quad lean & $268\pm74$ & $72\pm52$ \\
\quad shin$+$ & $110\pm38$ & $69\pm46$ \\
\quad shin$-$ & $293\pm55$ & $69\pm48$ \\
\quad thigh$+$ & $197\pm78$ & $79\pm54$ \\
\quad thigh$-$ & $298\pm53$ & $70\pm51$ \\
\quad leg$+$ & $153\pm62$ & $70\pm41$ \\
\quad leg$-$ & $109\pm64$ & $53\pm35$ \\
\quad leg asym & $54\pm27$ & $53\pm34$ \\
\quad average & $191\pm33$ & $68\pm47$ \\
\multicolumn{3}{l}{\emph{Humanoid family}} \\
\quad heavy & $1.1\pm0.0$ & $1.6\pm0.2$ \\
\quad lean & $0.5\pm0.0$ & $1.4\pm0.1$ \\
\quad shin$+$ & $1.1\pm0.1$ & $2.3\pm0.3$ \\
\quad shin$-$ & $1.0\pm0.0$ & $1.4\pm0.1$ \\
\quad thigh$+$ & $1.5\pm0.1$ & $2.2\pm0.1$ \\
\quad thigh$-$ & $0.9\pm0.1$ & $1.5\pm0.2$ \\
\quad leg$+$ & $1.5\pm0.1$ & $2.2\pm0.2$ \\
\quad leg$-$ & $0.0\pm0.0$ & $0.0\pm0.0$ \\
\quad leg asym & $2.0\pm0.1$ & $2.6\pm0.2$ \\
\quad average & $1.1\pm0.0$ & $1.7\pm0.2$ \\
\bottomrule
\end{tabular}
\end{table}

\begin{table}[h]
\caption{Per-body return of the frozen network with fixed embeddings and no deployment interaction, and of \ttma{} (mean $\pm$ standard deviation over five seeds). $\mrand$: random embedding drawn per dimension from a zero-mean Gaussian with the spread of the training embeddings. Zero-shot replaces the walk entry of $\mgnn$ with the average of the four task-table entries. Bold marks the largest mean per body. Per-body results of \ttmasel{} are in Table~\ref{tab:s-protocol}.}
\label{tab:s-fixed}
\centering
\small
\setlength{\tabcolsep}{3pt}
\begin{tabular}{lcccc}
\toprule
Body & $\mrand$ & zero-shot & $\mnear$ & \ttma{} \\
\midrule
\multicolumn{5}{l}{\emph{Walker family}} \\
\quad heavy & $56\pm76$ & $133\pm175$ & $883\pm47$ & $\mathbf{887\pm119}$ \\
\quad lean & $163\pm245$ & $450\pm472$ & $949\pm14$ & $\mathbf{965\pm15}$ \\
\quad shin$+$ & $130\pm188$ & $963\pm15$ & $895\pm47$ & $\mathbf{967\pm20}$ \\
\quad shin$-$ & $22\pm10$ & $944\pm8$ & $881\pm20$ & $\mathbf{945\pm14}$ \\
\quad thigh$+$ & $38\pm25$ & $944\pm19$ & $933\pm48$ & $\mathbf{969\pm18}$ \\
\quad thigh$-$ & $125\pm223$ & $\mathbf{923\pm39}$ & $632\pm107$ & $907\pm81$ \\
\quad leg$+$ & $14\pm8$ & $151\pm156$ & $340\pm139$ & $\mathbf{559\pm202}$ \\
\quad leg$-$ & $76\pm126$ & $421\pm49$ & $326\pm35$ & $\mathbf{485\pm64}$ \\
\quad leg asym & $35\pm26$ & $81\pm60$ & $131\pm67$ & $\mathbf{162\pm66}$ \\
\quad average & $73\pm39$ & $557\pm74$ & $664\pm18$ & $761\pm30$ \\
\multicolumn{5}{l}{\emph{Humanoid family}} \\
\quad heavy & $1.0\pm0.3$ & $144\pm159$ & $230\pm145$ & $\mathbf{281\pm137}$ \\
\quad lean & $85\pm188$ & $367\pm216$ & $446\pm85$ & $\mathbf{475\pm70}$ \\
\quad shin$+$ & $133\pm181$ & $\mathbf{522\pm166}$ & $493\pm173$ & $520\pm164$ \\
\quad shin$-$ & $60\pm134$ & $397\pm116$ & $358\pm107$ & $\mathbf{437\pm142}$ \\
\quad thigh$+$ & $28\pm40$ & $429\pm102$ & $462\pm81$ & $\mathbf{522\pm111}$ \\
\quad thigh$-$ & $42\pm92$ & $281\pm173$ & $361\pm104$ & $\mathbf{422\pm140}$ \\
\quad leg$+$ & $97\pm144$ & $466\pm152$ & $412\pm151$ & $\mathbf{500\pm173}$ \\
\quad leg$-$ & $9.7\pm21.8$ & $138\pm114$ & $197\pm64$ & $\mathbf{240\pm65}$ \\
\quad leg asym & $1.7\pm0.5$ & $129\pm70$ & $141\pm73$ & $\mathbf{156\pm77}$ \\
\quad average & $51\pm74$ & $319\pm61$ & $344\pm97$ & $395\pm109$ \\
\bottomrule
\end{tabular}
\end{table}

\begin{table}[h]
\caption{Per-body return of \ttma{} and its variants with the same budget of 1,000 control steps (mean $\pm$ standard deviation over five seeds). No ref.: \ttma{} without refinement (choice between $\mgnn$ and $\mnear$ by return alone); Sel.2: \ttmasel{} with these two candidates; \ttmasel{}: six candidates. Bold marks the largest mean per body.}
\label{tab:s-protocol}
\centering
\small
\setlength{\tabcolsep}{2.5pt}
\begin{tabular}{lcccc}
\toprule
Body & \ttma{} & No ref. & Sel.2 & \ttmasel{} \\
\midrule
\multicolumn{5}{l}{\emph{Walker family}} \\
\quad heavy & $887\pm119$ & $934\pm34$ & $\mathbf{952\pm36}$ & $941\pm31$ \\
\quad lean & $965\pm15$ & $968\pm13$ & $970\pm12$ & $\mathbf{987\pm1}$ \\
\quad shin$+$ & $967\pm20$ & $973\pm9$ & $\mathbf{975\pm11}$ & $974\pm11$ \\
\quad shin$-$ & $945\pm14$ & $938\pm24$ & $\mathbf{956\pm7}$ & $\mathbf{956\pm6}$ \\
\quad thigh$+$ & $969\pm18$ & $974\pm6$ & $\mathbf{980\pm5}$ & $\mathbf{980\pm4}$ \\
\quad thigh$-$ & $907\pm81$ & $908\pm94$ & $946\pm19$ & $\mathbf{956\pm6}$ \\
\quad leg$+$ & $559\pm202$ & $550\pm71$ & $491\pm61$ & $\mathbf{711\pm127}$ \\
\quad leg$-$ & $485\pm64$ & $469\pm68$ & $434\pm69$ & $\mathbf{538\pm45}$ \\
\quad leg asym & $162\pm66$ & $162\pm76$ & $\mathbf{168\pm70}$ & $143\pm85$ \\
\quad average & $761\pm30$ & $764\pm30$ & $763\pm15$ & $799\pm18$ \\
\multicolumn{5}{l}{\emph{Humanoid family}} \\
\quad heavy & $281\pm137$ & $\mathbf{285\pm143}$ & $261\pm171$ & $253\pm119$ \\
\quad lean & $475\pm70$ & $489\pm92$ & $466\pm81$ & $\mathbf{519\pm93}$ \\
\quad shin$+$ & $520\pm164$ & $\mathbf{542\pm175}$ & $523\pm175$ & $501\pm150$ \\
\quad shin$-$ & $\mathbf{437\pm142}$ & $431\pm152$ & $436\pm122$ & $418\pm110$ \\
\quad thigh$+$ & $522\pm111$ & $\mathbf{532\pm129}$ & $494\pm98$ & $455\pm77$ \\
\quad thigh$-$ & $\mathbf{422\pm140}$ & $414\pm130$ & $419\pm142$ & $421\pm114$ \\
\quad leg$+$ & $\mathbf{500\pm173}$ & $493\pm152$ & $452\pm157$ & $495\pm168$ \\
\quad leg$-$ & $240\pm65$ & $238\pm68$ & $219\pm90$ & $\mathbf{273\pm95}$ \\
\quad leg asym & $156\pm77$ & $145\pm67$ & $\mathbf{159\pm78}$ & $140\pm77$ \\
\quad average & $395\pm109$ & $397\pm112$ & $381\pm110$ & $386\pm96$ \\
\bottomrule
\end{tabular}
\end{table}

\begin{table}[h]
\caption{Per-body return of weight fine-tuning and network adaptation with the same budget of 1,000 control steps (mean $\pm$ standard deviation over five seeds). DC+FT: fine-tuning of the default-body DC-MPC specialist; Ours+FT: fine-tuning of the shared network with $\mnear$; \ttma{}+net: \ttma{} with the observation encoder and dynamics also updated. Bold marks the largest mean per body.}
\label{tab:s-adaptive}
\centering
\small
\setlength{\tabcolsep}{2.5pt}
\begin{tabular}{lcccc}
\toprule
Body & DC+FT & Ours+FT & \ttma{}+net & \ttma{} \\
\midrule
\multicolumn{5}{l}{\emph{Walker family}} \\
\quad heavy & $818\pm111$ & $732\pm178$ & $\mathbf{932\pm36}$ & $887\pm119$ \\
\quad lean & $891\pm90$ & $895\pm77$ & $\mathbf{975\pm10}$ & $965\pm15$ \\
\quad shin$+$ & $924\pm67$ & $943\pm27$ & $\mathbf{970\pm15}$ & $967\pm20$ \\
\quad shin$-$ & $864\pm64$ & $890\pm37$ & $\mathbf{945\pm13}$ & $\mathbf{945\pm14}$ \\
\quad thigh$+$ & $958\pm22$ & $917\pm87$ & $953\pm58$ & $\mathbf{969\pm18}$ \\
\quad thigh$-$ & $827\pm59$ & $590\pm125$ & $\mathbf{911\pm69}$ & $907\pm81$ \\
\quad leg$+$ & $\mathbf{902\pm57}$ & $704\pm206$ & $651\pm98$ & $559\pm202$ \\
\quad leg$-$ & $479\pm46$ & $283\pm16$ & $\mathbf{526\pm94}$ & $485\pm64$ \\
\quad leg asym & $\mathbf{273\pm98}$ & $266\pm60$ & $174\pm78$ & $162\pm66$ \\
\quad average & $771\pm31$ & $691\pm56$ & $782\pm36$ & $761\pm30$ \\
\multicolumn{5}{l}{\emph{Humanoid family}} \\
\quad heavy & $196\pm78$ & $164\pm115$ & $209\pm143$ & $\mathbf{281\pm137}$ \\
\quad lean & $265\pm35$ & $392\pm84$ & $\mathbf{484\pm87}$ & $475\pm70$ \\
\quad shin$+$ & $290\pm65$ & $394\pm87$ & $503\pm141$ & $\mathbf{520\pm164}$ \\
\quad shin$-$ & $221\pm71$ & $324\pm133$ & $355\pm82$ & $\mathbf{437\pm142}$ \\
\quad thigh$+$ & $278\pm68$ & $343\pm139$ & $512\pm152$ & $\mathbf{522\pm111}$ \\
\quad thigh$-$ & $205\pm79$ & $318\pm76$ & $400\pm104$ & $\mathbf{422\pm140}$ \\
\quad leg$+$ & $259\pm50$ & $310\pm99$ & $478\pm159$ & $\mathbf{500\pm173}$ \\
\quad leg$-$ & $142\pm53$ & $184\pm66$ & $222\pm66$ & $\mathbf{240\pm65}$ \\
\quad leg asym & $\mathbf{169\pm107}$ & $145\pm68$ & $152\pm74$ & $156\pm77$ \\
\quad average & $225\pm54$ & $286\pm79$ & $368\pm99$ & $395\pm109$ \\
\bottomrule
\end{tabular}
\end{table}

\begin{table}[h]
\caption{Per-body return on the twelve combined-change bodies (mean $\pm$ standard deviation over five seeds; five evaluation episodes per body and seed for every method). DC: default-body DC-MPC specialist; $\mgnn$ and $\mnear$: fixed embeddings without interaction ($\mgnn$ with the walk entry, as in Table 6 of the main paper); no ref.: \ttma{} without refinement (choice between $\mgnn$ and $\mnear$ by return alone). Bold marks the largest mean per body.}
\label{tab:s-fresh}
\centering
\small
\setlength{\tabcolsep}{1.8pt}
\begin{tabular}{lcccccc}
\toprule
Body & DC & $\mgnn$ & $\mnear$ & \ttma{} & no ref. & \ttmasel{} \\
\midrule
\multicolumn{7}{l}{\emph{Walker family}} \\
\quad mass$\times1.3$, legs$\times1.3$ & $\mathbf{435\pm131}$ & $119\pm214$ & $282\pm89$ & $319\pm227$ & $240\pm164$ & $354\pm263$ \\
\quad mass$\times0.7$, legs$\times0.7$ & $533\pm45$ & $299\pm324$ & $566\pm42$ & $654\pm73$ & $538\pm48$ & $\mathbf{754\pm71}$ \\
\quad mass$\times1.3$, legs$\times0.7$ & $453\pm47$ & $581\pm307$ & $468\pm63$ & $567\pm78$ & $634\pm108$ & $\mathbf{705\pm97}$ \\
\quad mass$\times0.7$, legs$\times1.3$ & $864\pm31$ & $236\pm411$ & $\mathbf{919\pm34}$ & $869\pm93$ & $893\pm83$ & $876\pm69$ \\
\quad thigh$\times1.3$, shin$\times0.7$ & $945\pm20$ & $940\pm20$ & $933\pm84$ & $937\pm79$ & $935\pm78$ & $\mathbf{961\pm16}$ \\
\quad thigh$\times0.7$, shin$\times1.3$ & $933\pm12$ & $\mathbf{951\pm10}$ & $946\pm20$ & $921\pm69$ & $892\pm120$ & $924\pm63$ \\
\multicolumn{7}{l}{\emph{Humanoid family}} \\
\quad mass$\times1.3$, legs$\times1.3$ & $190\pm81$ & $128\pm120$ & $216\pm152$ & $\mathbf{245\pm146}$ & $209\pm149$ & $212\pm128$ \\
\quad mass$\times0.7$, legs$\times0.7$ & $227\pm43$ & $246\pm150$ & $294\pm52$ & $293\pm51$ & $307\pm58$ & $\mathbf{327\pm73}$ \\
\quad mass$\times1.3$, legs$\times0.7$ & $216\pm66$ & $239\pm142$ & $254\pm101$ & $286\pm104$ & $278\pm111$ & $\mathbf{299\pm111}$ \\
\quad mass$\times0.7$, legs$\times1.3$ & $346\pm53$ & $458\pm109$ & $531\pm97$ & $529\pm71$ & $539\pm90$ & $\mathbf{554\pm102}$ \\
\quad thigh$\times1.3$, shin$\times0.7$ & $232\pm118$ & $278\pm144$ & $\mathbf{395\pm53}$ & $365\pm95$ & $391\pm82$ & $329\pm96$ \\
\quad thigh$\times0.7$, shin$\times1.3$ & $241\pm82$ & $325\pm149$ & $390\pm140$ & $381\pm131$ & $\mathbf{403\pm122}$ & $324\pm76$ \\
\bottomrule
\end{tabular}
\end{table}

\begin{table}[h]
\caption{Per-body return of \ttma{} run from a single start, without the return-based choice between two starts ($G=5$, $K=20$; mean $\pm$ standard deviation over five seeds; family averages in Table~4 of the main paper). Columns name the start: $\mzero$, body part set to zero; $\mavg$, body part averaged over all ten training bodies (both families); $\mgnn$ and $\mnear$, the two starts of \ttma{}. Every start uses the walk entry as task part. These runs are separate from those behind Table~2 of the main paper. Bold marks the largest mean per body.}
\label{tab:s-init}
\centering
\small
\setlength{\tabcolsep}{3pt}
\begin{tabular}{lcccc}
\toprule
Body & $\mzero$ & $\mavg$ & $\mgnn$ & $\mnear$ \\
\midrule
\multicolumn{5}{l}{\emph{Walker family}} \\
\quad heavy & $118\pm95$ & $829\pm132$ & $398\pm336$ & $\mathbf{900\pm42}$ \\
\quad lean & $197\pm181$ & $874\pm164$ & $535\pm412$ & $\mathbf{942\pm19}$ \\
\quad shin$+$ & $119\pm159$ & $710\pm281$ & $839\pm204$ & $\mathbf{888\pm50}$ \\
\quad shin$-$ & $135\pm149$ & $859\pm30$ & $\mathbf{946\pm10}$ & $870\pm26$ \\
\quad thigh$+$ & $87\pm81$ & $647\pm329$ & $\mathbf{955\pm17}$ & $841\pm115$ \\
\quad thigh$-$ & $154\pm143$ & $615\pm167$ & $\mathbf{914\pm21}$ & $629\pm90$ \\
\quad leg$+$ & $77\pm67$ & $\mathbf{325\pm243}$ & $274\pm295$ & $289\pm122$ \\
\quad leg$-$ & $115\pm89$ & $326\pm45$ & $\mathbf{382\pm145}$ & $356\pm35$ \\
\quad leg asym & $60\pm57$ & $110\pm43$ & $93\pm60$ & $\mathbf{144\pm63}$ \\
\quad average & $118\pm104$ & $588\pm114$ & $593\pm121$ & $651\pm9$ \\
\multicolumn{5}{l}{\emph{Humanoid family}} \\
\quad heavy & $148\pm151$ & $53\pm98$ & $176\pm167$ & $\mathbf{232\pm147}$ \\
\quad lean & $\mathbf{445\pm89}$ & $158\pm228$ & $387\pm229$ & $433\pm85$ \\
\quad shin$+$ & $452\pm177$ & $156\pm226$ & $\mathbf{507\pm162}$ & $487\pm154$ \\
\quad shin$-$ & $315\pm84$ & $119\pm169$ & $\mathbf{411\pm129}$ & $353\pm105$ \\
\quad thigh$+$ & $409\pm92$ & $150\pm204$ & $\mathbf{472\pm89}$ & $448\pm80$ \\
\quad thigh$-$ & $327\pm87$ & $126\pm130$ & $280\pm169$ & $\mathbf{370\pm124}$ \\
\quad leg$+$ & $346\pm155$ & $111\pm153$ & $\mathbf{459\pm122}$ & $406\pm152$ \\
\quad leg$-$ & $201\pm62$ & $69\pm104$ & $147\pm103$ & $\mathbf{205\pm67}$ \\
\quad leg asym & $137\pm64$ & $44\pm61$ & $124\pm71$ & $\mathbf{142\pm74}$ \\
\quad average & $309\pm83$ & $109\pm150$ & $329\pm71$ & $342\pm97$ \\
\bottomrule
\end{tabular}
\end{table}

\begin{table}[h]
\caption{Per-body return of the model retrained without the discriminative term (mean $\pm$ standard deviation over five seeds). $\mnear$: fixed default-body embedding of this model; \ttmasel{}: selection among the six candidates of this model.}
\label{tab:s-mdisc}
\centering
\small
\setlength{\tabcolsep}{3pt}
\begin{tabular}{lcccc}
\toprule
Body & zero-shot & $\mnear$ & \ttma{} & \ttmasel{} \\
\midrule
\multicolumn{5}{l}{\emph{Walker family}} \\
\quad heavy & $354\pm434$ & $826\pm159$ & $868\pm90$ & $838\pm100$ \\
\quad lean & $815\pm256$ & $937\pm37$ & $936\pm32$ & $985\pm2$ \\
\quad shin$+$ & $771\pm407$ & $808\pm88$ & $891\pm143$ & $972\pm4$ \\
\quad shin$-$ & $916\pm48$ & $854\pm41$ & $884\pm32$ & $952\pm5$ \\
\quad thigh$+$ & $913\pm83$ & $851\pm73$ & $826\pm105$ & $981\pm3$ \\
\quad thigh$-$ & $915\pm27$ & $637\pm88$ & $897\pm123$ & $944\pm23$ \\
\quad leg$+$ & $208\pm248$ & $300\pm138$ & $369\pm137$ & $521\pm261$ \\
\quad leg$-$ & $414\pm37$ & $265\pm90$ & $416\pm61$ & $505\pm56$ \\
\quad leg asym & $62\pm40$ & $123\pm68$ & $139\pm64$ & $178\pm90$ \\
\quad average & $597\pm114$ & $622\pm42$ & $692\pm37$ & $764\pm46$ \\
\multicolumn{5}{l}{\emph{Humanoid family}} \\
\quad heavy & $138\pm144$ & $116\pm67$ & $178\pm141$ & $147\pm94$ \\
\quad lean & $322\pm217$ & $245\pm147$ & $280\pm189$ & $334\pm210$ \\
\quad shin$+$ & $396\pm339$ & $390\pm328$ & $392\pm298$ & $432\pm329$ \\
\quad shin$-$ & $309\pm271$ & $254\pm196$ & $321\pm285$ & $329\pm280$ \\
\quad thigh$+$ & $331\pm266$ & $316\pm257$ & $325\pm267$ & $347\pm273$ \\
\quad thigh$-$ & $332\pm321$ & $236\pm214$ & $314\pm305$ & $364\pm334$ \\
\quad leg$+$ & $324\pm258$ & $250\pm203$ & $338\pm269$ & $381\pm307$ \\
\quad leg$-$ & $187\pm128$ & $131\pm84$ & $180\pm128$ & $207\pm150$ \\
\quad leg asym & $85\pm57$ & $84\pm59$ & $85\pm58$ & $89\pm51$ \\
\quad average & $269\pm206$ & $225\pm161$ & $268\pm201$ & $292\pm215$ \\
\bottomrule
\end{tabular}
\end{table}

\begin{table}[h]
\caption{Paired per-seed differences between methods: mean difference, 95\% $t$-interval over the five seeds, and the number of seeds in which the difference is positive. All rows use the same evaluation episodes as Tables~2, 3, 6, and~7 of the main paper, whose per-body values are in Table~2 of the main paper and Tables~\ref{tab:s-fixed}--\ref{tab:s-fresh} and~\ref{tab:s-mdisc}.}
\label{tab:s-paired}
\centering
\small
\setlength{\tabcolsep}{4pt}
\begin{tabular}{lcccc}
\toprule
 & \multicolumn{2}{c}{Walker} & \multicolumn{2}{c}{Humanoid} \\
\cmidrule(lr){2-3}\cmidrule(lr){4-5}
Comparison & difference & $>0$ & difference & $>0$ \\
\midrule
\multicolumn{5}{l}{\emph{Eighteen held-out bodies}} \\
\ttma{} $-$ zero-shot & $+204$ $[125, 283]$ & 5/5 & $+75$ $[-40, 191]$ & 5/5 \\
\ttma{} $-$ fixed $\mnear$ & $+97$ $[57, 137]$ & 5/5 & $+50$ $[28, 73]$ & 5/5 \\
\ttma{} $-$ DC-MPC specialist & $+160$ $[117, 202]$ & 5/5 & $+162$ $[7, 318]$ & 4/5 \\
\ttma{} $-$ DC-MPC\,+\,fine-tuning & $-10$ $[-61, 41]$ & 1/5 & $+170$ $[19, 320]$ & 5/5 \\
\ttma{} $-$ \method{}\,+\,fine-tuning & $+69$ $[-10, 149]$ & 5/5 & $+109$ $[31, 186]$ & 5/5 \\
\ttma{}\,+\,network $-$ \ttma{} & $+21$ $[-1, 43]$ & 5/5 & $-26$ $[-49, -4]$ & 0/5 \\
\ttma{} $-$ \ttma{} without refinement & $-3$ $[-38, 31]$ & 2/5 & $-2$ $[-15, 11]$ & 2/5 \\
\ttmasel{} (2 cand.) $-$ \ttma{} without refinement & $-1$ $[-21, 20]$ & 2/5 & $-16$ $[-41, 9]$ & 1/5 \\
\ttmasel{} (6 cand.) $-$ \ttmasel{} (2 cand.) & $+35$ $[17, 53]$ & 5/5 & $+5$ $[-33, 44]$ & 4/5 \\
\ttmasel{} $-$ \ttma{} & $+38$ $[0.3, 76]$ & 4/5 & $-9$ $[-34, 17]$ & 2/5 \\
\ttmasel{} $-$ zero-shot & $+242$ $[158, 326]$ & 5/5 & $+67$ $[-25, 159]$ & 5/5 \\
\addlinespace
\multicolumn{5}{l}{\emph{Twelve combined-change bodies}} \\
\ttma{} $-$ fixed $\mnear$ & $+25$ $[-82, 132]$ & 3/5 & $+3$ $[-30, 36]$ & 2/5 \\
\ttma{} $-$ fixed $\mgnn$ & $+190$ $[69, 311]$ & 5/5 & $+71$ $[-0.2, 141]$ & 5/5 \\
\ttma{} $-$ DC-MPC specialist & $+17$ $[-106, 141]$ & 2/5 & $+108$ $[-17, 233]$ & 4/5 \\
\ttmasel{} $-$ fixed $\mnear$ & $+76$ $[17, 136]$ & 5/5 & $-6$ $[-42, 30]$ & 2/5 \\
\ttmasel{} $-$ \ttma{} & $+51$ $[-23, 125]$ & 3/5 & $-9$ $[-43, 25]$ & 1/5 \\
\addlinespace
\multicolumn{5}{l}{\emph{Model trained without the discriminative term (held-out bodies)}} \\
\ttma{} $-$ fixed $\mnear$ & $+69$ $[21, 117]$ & 5/5 & $+43$ $[-14, 100]$ & 5/5 \\
\ttma{} $-$ zero-shot & $+95$ $[-33, 224]$ & 5/5 & $-2$ $[-14, 11]$ & 2/5 \\
\ttmasel{} $-$ zero-shot & $+167$ $[43, 292]$ & 5/5 & $+23$ $[6, 39]$ & 5/5 \\
\bottomrule
\end{tabular}
\end{table}

\clearpage
\section{Deployment Behavior}
\label{sec:s-behavior}
\begin{figure}[H]
\centering
\includegraphics[width=0.55\textwidth]{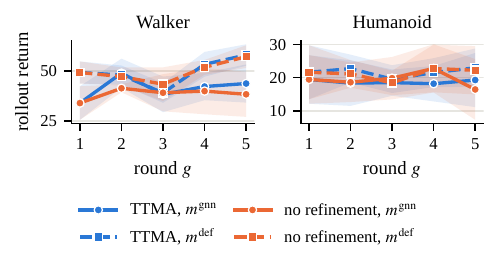}
\caption{Return of the 50-step rollout (100 simulator steps) of each round of \ttma{}, per start, with 20 Adam steps between rounds (blue) and without updates (orange, \ttma{} without refinement), averaged over the nine held-out bodies of a family; mean and standard deviation over five seeds. Round 1 uses the starting embedding.}
\label{fig:s-rounds}
\Description{Four panels showing rollout returns across five TTMA rounds from each start for walker and humanoid families, comparing 20 Adam steps between rounds against no gradient updates.}
\end{figure}

Table~\ref{tab:s-picks} lists the candidate that \ttmasel{} chooses on each held-out body. Table~\ref{tab:s-selection} gives the start that \ttma{} kept in the runs behind the main results. Figure~\ref{fig:s-rounds} shows the return of the 50-step rollout of each round of \ttma{} with and without gradient updates. Its blue curves come from a re-run of \ttma{} with identical settings that also records the return of every round; the family averages of this re-run (768 for walkers, 390 for humanoids) are close to those of Table~2 of the main paper (761 and 395). The orange curves come from the runs of \ttma{} without refinement in Table~3 of the main paper.

\begin{table}[h]
\caption{Candidate chosen by \ttmasel{} on each held-out body (number of seeds out of five). Rows are held-out bodies (heavy, lean: mass $\times1.5$, $\times0.6$); entries name $\mgnn$ or the embedding of a training body of the family (default; heavy, lean: mass $\times1.2$, $\times0.8$; long-leg, short-leg: both leg segments $\times1.2$, $\times0.8$). No term: model trained without the discriminative term (Section~4.4 of the main paper).}
\label{tab:s-picks}
\centering
\small
\setlength{\tabcolsep}{3pt}
\begin{tabular}{lllll}
\toprule
Body & Walker & Humanoid & Walker (no term) & Humanoid (no term) \\
\midrule
heavy & default 3, heavy 1, lean 1 & heavy 3, lean 1, default 1 & lean 3, default 2 & heavy 2, default 2, short-leg 1 \\
lean & lean 5 & lean 5 & lean 5 & lean 5 \\
shin$+$ & $\mgnn$ 4, long-leg 1 & lean 2, long-leg 2, default 1 & $\mgnn$ 4, long-leg 1 & lean 2, $\mgnn$ 2, long-leg 1 \\
shin$-$ & short-leg 5 & short-leg 4, lean 1 & short-leg 5 & short-leg 2, $\mgnn$ 2, lean 1 \\
thigh$+$ & long-leg 5 & lean 2, long-leg 2, $\mgnn$ 1 & long-leg 5 & long-leg 2, lean 2, $\mgnn$ 1 \\
thigh$-$ & $\mgnn$ 3, short-leg 2 & short-leg 4, lean 1 & $\mgnn$ 4, short-leg 1 & short-leg 3, $\mgnn$ 1, lean 1 \\
leg$+$ & long-leg 3, lean 1, default 1 & long-leg 5 & lean 3, long-leg 2 & long-leg 4, lean 1 \\
leg$-$ & short-leg 5 & short-leg 5 & short-leg 4, $\mgnn$ 1 & short-leg 4, lean 1 \\
leg asym & lean 3, short-leg 2 & lean 4, short-leg 1 & lean 3, short-leg 2 & lean 5 \\
\bottomrule
\end{tabular}
\end{table}

\begin{table}[h]
\caption{Start deployed by \ttma{} in the runs behind the main results: number of seeds (out of five) in which the embedding refined from $\mgnn$ was deployed, and the mean return of the 200-step selection rollouts from each start.}
\label{tab:s-selection}
\centering
\small
\setlength{\tabcolsep}{4pt}
\begin{tabular}{lcccccc}
\toprule
 & \multicolumn{3}{c}{Walker} & \multicolumn{3}{c}{Humanoid} \\
\cmidrule(lr){2-4}\cmidrule(lr){5-7}
Body & $\mgnn$ chosen & $R_{\mathrm{sel}}(\mgnn)$ & $R_{\mathrm{sel}}(\mnear)$ & $\mgnn$ chosen & $R_{\mathrm{sel}}(\mgnn)$ & $R_{\mathrm{sel}}(\mnear)$ \\
\midrule
heavy & 1/5 & 169 & 267 & 3/5 & 61 & 92 \\
lean & 1/5 & 209 & 364 & 3/5 & 117 & 140 \\
shin$+$ & 5/5 & 377 & 335 & 1/5 & 133 & 177 \\
shin$-$ & 4/5 & 355 & 290 & 4/5 & 119 & 99 \\
thigh$+$ & 3/5 & 291 & 341 & 2/5 & 144 & 155 \\
thigh$-$ & 4/5 & 263 & 214 & 4/5 & 100 & 116 \\
leg$+$ & 1/5 & 141 & 184 & 4/5 & 159 & 136 \\
leg$-$ & 5/5 & 162 & 107 & 3/5 & 48 & 62 \\
leg asym & 0/5 & 32 & 66 & 2/5 & 52 & 61 \\
\addlinespace
total & 24/45 & & & 26/45 & & \\
\bottomrule
\end{tabular}
\end{table}

\end{document}